\documentclass{article}
\pdftrailerid{}
\usepackage{microtype}
\usepackage{graphicx}
\usepackage{subfigure}
\usepackage{booktabs}
\usepackage{array}
\PassOptionsToPackage{hyphens}{url}
\usepackage{CJKutf8}
\usepackage{placeins}
\usepackage{float}
\usepackage{hyperref}

\usepackage{xcolor}

\usepackage[accepted]{mlsys2025}
\usepackage{etoolbox}
\makeatletter
\patchcmd{\printAffiliationsAndNotice}
  {\ \\ \Notice@String}
  {}
  {}
  {\PackageWarning{mlsys-patch}{Notice removal failed}}
\patchcmd{\printAffiliationsAndNotice}
  {Correspondence to:}
  {%
    \textsuperscript{*}Equal contribution.
    \textsuperscript{\ensuremath{\dagger}}Project lead.
    \textsuperscript{\ensuremath{\ddagger}}Correspondence to:%
  }
  {}
  {\PackageWarning{mlsys-patch}{Correspondence patch failed}}
\makeatother

\usepackage{amsmath,amssymb}
\usepackage{multirow}
\usepackage{xspace}
\usepackage{algorithm}
\usepackage{algorithmic}
\usepackage{tikz}
\usetikzlibrary{arrows.meta,positioning,fit,backgrounds,calc}

\newcommand{\sys}{TurboReflect\xspace}

\newcommand{\para}[1]{\smallskip\noindent\textbf{#1}\hspace{0.5em}}

\newsavebox{\phTestBox}
\newlength{\phNeed}
\newcommand{\phLabel}{\textcolor{red}{\textbf{[Placeholder]}} }
\newcommand{\phTry}[3]{\sbox{\phTestBox}{\parbox[t]{#1}{#2\raggedright\phLabel#3}}\setlength{\phNeed}{\dimexpr\ht\phTestBox+\dp\phTestBox+2pt\relax}}
\newcommand{\phFit}[3]{\def\phSize{\footnotesize}\phTry{#1}{\footnotesize}{#3}\ifdim\phNeed>#2\relax\def\phSize{\scriptsize}\phTry{#1}{\scriptsize}{#3}\fi
  \ifdim\phNeed>#2\relax\def\phSize{\tiny}\phTry{#1}{\tiny}{#3}\fi
  \ifdim\phNeed<#2\relax\setlength{\phNeed}{#2}\fi
  \fbox{\parbox[c][\phNeed][c]{#1}{\phSize\raggedright\phLabel#3}}}

\newcommand{\vllm}{vLLM\xspace}
\newcommand{\vllmfull}{vLLM++\xspace}
\newcommand{\vllmfullnopd}{vLLM++ w/o P/D\xspace}
\newcommand{\sysnopd}{TurboReflect w/o P/D\xspace}

\newcommand{\nativepd}{Standard P/D\xspace}

\newcommand{\glm}{GLM-4.7-Flash\xspace}
\newcommand{\qdense}{Qwen3-14B\xspace}
\newcommand{\qhybrid}{Qwen3.8-27B\xspace}
\newcommand{\kimi}{Kimi-K2.6\xspace}
\newcommand{\devgpu}{RTX PRO 6000 (sm\_120) development GPU\xspace}

\newcommand{\DL}{\mathrm{DL}}

\newcommand{\Tkv}{T_{\mathrm{kv}}}
\newcommand{\cstep}{c_{\mathrm{step}}}
\newcommand{\lmin}{\ell_{\min}}
\newcommand{\epsseg}{\epsilon_{\mathrm{seg}}}
\newcommand{\Pset}{\mathcal{P}}
\newcommand{\Dset}{\mathcal{D}}
\newcommand{\Tedges}{\mathcal{E}_B}
\newcommand{\psucc}{\hat p_{\mathrm{succ}}}   

\newtheorem{proposition}{Proposition}

\newcommand{\best}[1]{\textbf{#1}}
\newcommand{\scnd}[1]{\underline{#1}}
\newcommand{\ours}{\textbf{\sys}}
\newcommand{\oursnopd}{\textbf{\sysnopd}}

\newcommand{\lo}{\ensuremath{\downarrow}}
\newcommand{\hi}{\ensuremath{\uparrow}}

\mlsystitlerunning{TurboReflect: Infrastructure Optimization for Efficient Agentic Reflection}

\begin{document}

\twocolumn[
\mlsystitle{TurboReflect: Infrastructure Optimization for Efficient Agentic Reflection}

\mlsyssetsymbol{equal}{*}
\mlsyssetsymbol{lead}{\ensuremath{\dagger}}
\mlsyssetsymbol{corresponding}{\ensuremath{\ddagger}}

\begin{mlsysauthorlist}
\mlsysauthor{Ruixuan An}{1,equal}
\mlsysauthor{Zeyu Zhang}{1,equal,lead}
\mlsysauthor{Xinxin Tang}{1}
\mlsysauthor{Dong Gong}{1,corresponding}
\end{mlsysauthorlist}

\mlsysaffiliation{1}{Artificer AI Lab, School of Computer Science and Engineering, UNSW Sydney}

\mlsyscorrespondingauthor{Dong Gong}{dong.gong@unsw.edu.au}

\mlsyskeywords{LLM inference, agentic reflection, KV cache, speculative decoding, prefill--decode disaggregation}

\vskip 0.3in

\begin{abstract}
Agentic reflection improves the reliability of large language models (LLMs) by chaining generation, feedback, and refinement stages over a shared context, while multiplying their inference cost.
However, efficient agentic reflection faces two coupled challenges: inference engines run each stage as an independent request, causing redundant prefill of the shared context, and accelerating redundant decoding under KV cache quantization incurs deployment-dependent verification time over this context that can cancel its gains.
We propose \textbf{\sys}, a training-free, model-agnostic system that accelerates each reflection program as one unit.
For the first challenge, \emph{program-level context reuse} resumes each later stage from its predecessor's KV cache in place, KV cache quantization fits more resident contexts, and \emph{locality-aware prefill--decode (P/D) disaggregation} favors the instance that holds each stage's context, within a relative decode-latency budget $\delta$.
For the second, \emph{adaptive draft length} sets draft lengths from verification times measured on the deployment.
Evaluated on offline batches over an internal agentic benchmark, LongBench-Internal, across four models spanning latent, grouped-query, and hybrid attention, \sys reduces cost by up to 3.1$\times$ and decode latency by up to 5.2$\times$ relative to \vllm, and reduces cost by up to 2.7$\times$ even when vLLM enables its native speculative decoding, KV cache quantization, and P/D disaggregation, while preserving overall task performance.
Code:~\url{https://github.com/Artificer-AI-Lab/TurboReflect}.
\end{abstract}
]

\printAffiliationsAndNotice{}

\raggedbottom
\section{Introduction}\label{sec:intro}

Agentic reflection improves the reliability of large language models (LLMs) through a loop of generation, feedback, and refinement.
Self-correction methods such as self-refinement, verbal reinforcement, and tool-interactive critiquing improve code generation, reasoning, and planning without retraining~\cite{madaan2023selfrefine,shinn2023reflexion,gou2024critic}.
\begin{figure}[!t]
\centering
\includegraphics[width=\linewidth]{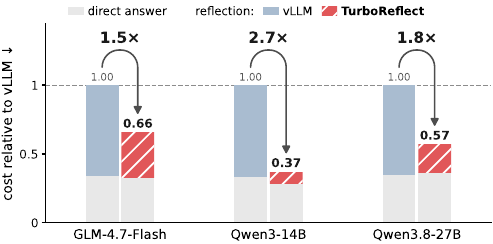}
\caption{\textbf{\sys makes agentic reflection 1.5--2.7$\times$ cheaper.} Cost of three-stage reflection programs at 128k on 4$\times$H200, relative to \vllm. \sys runs 2P2D with $\delta=1$. The grey base of each bar is a direct answer from the generation stage alone, and the colored part is the cost that reflection adds.}
\label{fig:headline}
\end{figure}
The same loop now serves as a training objective~\cite{qu2024recursive,kumar2025training} and as a way to scale test-time compute~\cite{snell2025scaling} in program debugging, plan repair, answer verification~\cite{chen2024teaching,kim2023language,dhuliawala2024chain}, and multi-agent workflows~\cite{hong2024metagpt,qian2024chatdev}.
As these workflows scale toward longer contexts and more rounds, reflection multiplies inference cost: every stage re-reads the full context, so on \vllm a three-stage reflection program costs about three times a direct answer (Figure~\ref{fig:headline}), and recent evaluations now report inference cost directly~\cite{butler2025finding,kapoor2026holistic,kim2026cost}.
Inference engines~\cite{kwon2023efficient,nvidia2023tensorrtllm,zheng2024sglang,vllmteam2025vllm} and agent systems~\cite{lin2024parrot,luo2026agentix} accelerate individual calls and general workflows, but they run each reflection stage as an independent request.

Efficient agentic reflection therefore faces two coupled challenges.
(1)~\emph{Redundant prefill.}
Each stage's output is appended to the next prompt, so a later stage could resume from its predecessor's KV cache, but request-level engines let this cache be evicted under load before the successor arrives, and the successor prefills the shared context again; even with vLLM's prefix caching and KV cache quantization, later stages on text tasks reuse only 6--39\% of it (\S\ref{sec:eval-e2e}).
Standard prefill--decode (P/D) disaggregation~\cite{zhong2024distserve,patel2024splitwise} also routes later stages to prefill instances that recompute or re-transfer the context a decode instance already holds.
(2)~\emph{Redundant decoding.}
Refinements copy a median of 46--98\% of their tokens from the response they refine (Appendix~\ref{app:bench}), and retrieval-based speculative decoding~\cite{saxena2023prompt,oliaro2025suffixdecoding,dumitru2025copyspec} can draft these spans, but each draft token is verified over the whole shared context, so verification time depends on context length~\cite{sadhukhan2025magicdec}, the attention kernel, and KV precision.
Draft lengths set from acceptance alone or from time models of token count, draft length, or batch size can offset or even reverse this speedup: under KV cache quantization on \glm, \vllm's native SuffixDecoding makes reflection 25\% more expensive than not drafting (\S\ref{sec:eval-vb}).
The two challenges are coupled through the KV cache: keeping contexts resident calls for KV cache quantization~\cite{hooper2024kvquant,liu2024kivi,kubler2026state}, whose precision sets the verification time and thus the best draft length.

We propose \textbf{\sys}, a training-free, model-agnostic system that accelerates each reflection program as one unit.
(1)~For redundant prefill, \emph{program-level context reuse} makes the program, not the request, the unit of KV management: \sys holds each finished stage's KV cache until its successor arrives and never counts these blocks as free during admission, so each later stage prefills only its new tokens, with no prediction of when successors return.
KV cache quantization fits more of these resident contexts, and \emph{locality-aware P/D disaggregation} runs each later stage, by default, on the decode instance that holds its context, with a \emph{relative decode-latency budget}~$\delta$ bounding the slowdown that this in-place prefill causes to decoding.
(2)~For redundant decoding, \emph{adaptive draft length} measures verification time once on the deployment for each KV precision and truncates every request's draft to the length that saves the most time.

In summary, we make three contributions:
\begin{itemize}
\item We propose \sys, a training-free, model-agnostic system that addresses redundant prefill with program-level context reuse and locality-aware P/D disaggregation (\S\ref{sec:design-inherit}, \S\ref{sec:design-pd}), and we bound the decode slowdown that its in-place prefill adds under a relative decode-latency budget $\delta$ (Proposition~\ref{prop:budget}).
\item Within \sys, we design adaptive draft length, which addresses redundant decoding by setting each draft length from verification times measured on the deployment for each KV precision, keeping speculative decoding compatible with KV cache quantization (\S\ref{sec:design-spec}).
\item We conduct extensive evaluations across four models from three attention families on LongBench-Internal, demonstrating that \sys reduces cost by up to 3.1$\times$ and decode latency by up to 5.2$\times$ relative to \vllm, and reduces cost by up to 2.7$\times$ even relative to \vllmfull, while preserving overall task performance (\S\ref{sec:eval}).
\end{itemize}

\section{Related Work}\label{sec:related}

\para{Inference engines and program-aware runtimes.}
Inference engines such as vLLM~\cite{kwon2023efficient,vllmteam2025vllm}, SGLang~\cite{zheng2024sglang}, and TensorRT-LLM~\cite{nvidia2023tensorrtllm} provide iteration-level batching~\cite{yu2022orca}, paged KV caching, chunked prefill~\cite{agrawal2024taming}, and optimized attention kernels~\cite{shah2024flashattention3,ye2025flashinfer}.
Program-aware runtimes such as SGLang, Parrot~\cite{lin2024parrot}, and Agentix~\cite{luo2026agentix} expose the dependencies between a workflow's calls, but each call still runs inside the engine as an independent request; \sys instead passes reflection's chain structure into the engine to hold each stage's KV cache for its successor.

\para{Cross-call KV cache retention.}
Prefix caching reuses KV blocks across shared prompt prefixes, and tiered stores offload KV states to host memory or storage across turns~\cite{gao2024cost}.
For multi-call agents, recent policies guide KV residency using return-time estimates~\cite{abhyankar2024infercept,li2025continuum}, workflow graphs~\cite{pan2025kvflow} or program state~\cite{kang2026thunderagent}, queued or resident KV state~\cite{xie2026peek,jiang2026coda}, or aggregate cache pressure~\cite{chen2026concur}, while hybrid-model caches extend reuse to recurrent states~\cite{pan2025marconi,zhang2025jenga}.
Since each reflection stage is submitted as soon as its predecessor completes, \sys requires no return-time estimate; it retains the predecessor's KV blocks for the successor and excludes them from the free pool during admission.

\para{Speculative decoding and KV cache quantization.}
Speculative decoding drafts tokens with draft models or trained heads~\cite{leviathan2023fast,chen2023accelerating,cai2024medusa,li2025eagle3} or retrieves them training-free from the prompt and earlier outputs~\cite{saxena2023prompt,oliaro2025suffixdecoding,dumitru2025copyspec}, while KV cache quantization reduces per-request memory~\cite{hooper2024kvquant,liu2024kivi,lin2025qserve,kubler2026state} and alters the attention kernels used during verification.
Because verification dominates speculative decoding~\cite{liu2026speculative} and varies with batch size, sequence length, or active experts~\cite{su2023synergy,sadhukhan2025magicdec,huang2025moesd}, adaptive methods adjust draft lengths from acceptance alone, as in SuffixDecoding, or from generic time models~\cite{liu2024turbospec,chen2024sequoia,ziashahabi2026aspire,liu2026dcut,vllm2026adaptive,delfin2026adaptive}.
In reflection, each verified draft attends over the shared context, so verification time also depends on context length, attention kernel, and KV precision, which adaptive draft length measures on the deployment.

\para{Prefill--decode disaggregation for multi-turn workloads.}
P/D disaggregation separates prefill and decode onto distinct instances to avoid prefill stalls~\cite{zhong2024distserve,patel2024splitwise}, and recent systems add cross-turn KV pooling~\cite{hu2024memserve,qin2025mooncake,wu2026dualpath}, cache-aware routing~\cite{srivatsa2025preble}, per-turn prefill placement~\cite{he2026efficient,li2026not}, and absolute latency SLOs~\cite{xu2026crossflow,arun2026towards}.
In batch inference, however, disaggregation can lower GPU utilization and vary severalfold in cost across P/D splits~\cite{zhao2026blendserve,xu2026batchgen}.
In reflection, a later stage's context already resides on the decode instance where its predecessor finished; locality-aware P/D runs the stage there by default instead of recomputing or re-transferring that context, within a relative decode-latency budget $\delta$.

\section{TurboReflect}\label{sec:design}\label{sec:programs}\label{sec:motivation}

\begin{figure*}[t]
\centering
\includegraphics[width=\textwidth]{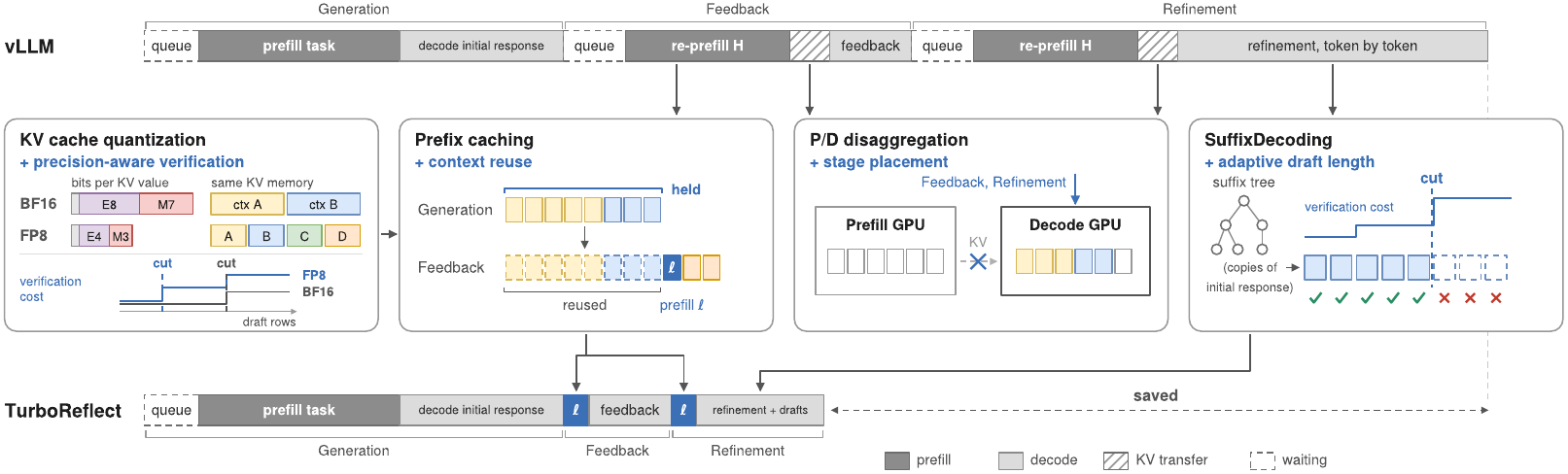}
\caption{\textbf{Overview of \sys.} On \vllm (top), each later stage re-prefills the shared context, moves its KV across instances under standard P/D, and decodes copied text token by token. \sys (bottom) removes this repeated work with four components, each extending a standard inference technique (black) with what reflection needs (blue).}
\label{fig:overview}
\end{figure*}

\subsection{Overview}\label{sec:design-overview}

\sys is a program-level acceleration system for agentic reflection.
We model each reflection program as a chain-structured LM program~\cite{zheng2024sglang,lin2024parrot} whose generation, feedback, and refinement stages run in sequence, optionally over several rounds or with feedback and refinement merged into one stage; each successor is submitted once its predecessor finishes.
Each later stage's prompt therefore consists of a \emph{matched prefix} $H$, whose KV cache the predecessor already computed, followed by an \emph{append} $\ell$, which holds the predecessor's output and the new stage instruction.
\sys minimizes cost, which on a fixed batch and node is proportional to the batch makespan (Appendix~\ref{app:setup}).
Adaptive draft length and locality-aware P/D decide with times predicted on the deployment (model, GPU, kernel, and KV precision).

We co-design four components around this structure, as Figure~\ref{fig:overview} summarizes.
For redundant prefill, context reuse (\S\ref{sec:design-inherit}) retains each finished stage's KV cache for its successor so that later stages prefill only $\ell$, and under P/D disaggregation, locality-aware P/D (\S\ref{sec:design-pd}) runs each later stage where its KV cache already resides, bounding in-place prefill on decode instances with a relative decode-latency budget $\delta$.
For redundant decoding, adaptive draft length (\S\ref{sec:design-spec}) drafts the tokens a refinement copies from the program's context and truncates each draft to what repays its verification time on the deployment.
KV cache quantization (\S\ref{sec:design-fp8}) links both problems: it fits more resident contexts in GPU memory, and because the KV precision changes verification time, verification is precision-aware; all time models are calibrated on the deployment (\S\ref{sec:design-calib}).

\subsection{Program-Level Context Reuse}\label{sec:design-inherit}\label{sec:motivation-evict}

Context reuse removes redundant prefill.
Because each stage's output is appended to the next prompt, a finished stage's KV blocks hold the matched prefix $H$ that its successor will read, yet the successor arrives and queues only after the predecessor's output returns.
Standard prefix caching~\cite{vllmteam2025vllm} marks a finished stage's blocks as free at once and evicts them in least-recently-used order, so under queueing load new arrivals evict them before the successor is admitted, forcing it to recompute $H$.
We therefore manage KV retention and admission per program rather than per request (Appendix~\ref{app:inherit}), so each later stage reuses its predecessor's KV blocks in place and prefills only $\ell$ while keeping outputs exact.

\para{Inter-stage hold and arrival reservation.}
We cover the finish-to-admission gap with a \emph{hold} until the successor arrives, while the engine does not yet know where $H$ ends, and with an \emph{arrival reservation} from arrival to admission, once the prompt template fixes $H$.
When a stage finishes, we hold the full KV state of its prompt and output under the program's identity.
Release is event-driven, ending the hold as soon as the successor arrives with no prediction of when it returns, while an online-learned arrival probability estimate expires the hold of a program's final stage, whose successor never comes.
Upon arrival, following PEEK~\cite{xie2026peek}, we convert the matched blocks into an arrival reservation until admission and return the unmatched tail to the evictable cache.

\para{Retention-aware admission.}
We order the three demands on the KV pool explicitly: running requests' token growth first, held and reserved contexts second, and new stage admissions last.
Held and reserved blocks never count as free during admission, and we admit a candidate stage only when enough free blocks remain for each running request's next decode step, draft tokens included, and for the candidate's remaining prompt.
When a running request cannot grow, holds yield first by ascending arrival probability estimate, then arrival reservations, before preemption occurs.
We also prioritize ready successors over new first stages, since finishing started programs releases their held KV earlier and shortens batch makespan.

In hybrid models that interleave attention with linear recurrent layers such as Gated DeltaNet~\cite{yang2025gated}, resuming a successor also requires the recurrent state at the end of its matched prefix~\cite{pan2025marconi}.
Because recurrent states are materialized only at block-aligned chunk boundaries during prefill, we hold these boundary states alongside the KV blocks and charge them to the pool, so each successor resumes from the deepest boundary state within $H$ and recomputes only a short tail.

\subsection{Adaptive Draft Length}\label{sec:design-spec}\label{sec:motivation-spec}

\begin{figure}[t]
\centering
\includegraphics[width=\linewidth]{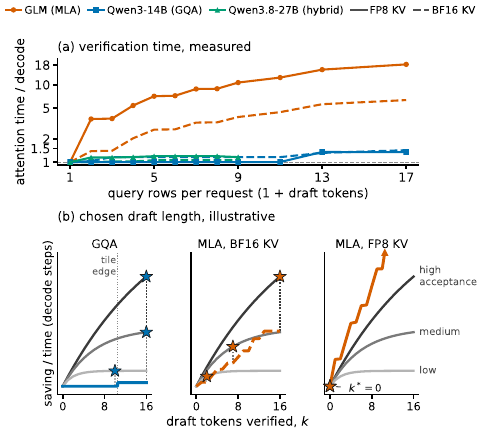}
\caption{\textbf{The time of verifying a draft depends on the deployment, and so does the chosen draft length.} (a)~A request's attention time relative to its one-row decode against its query rows (128k, H200). (b)~The chosen draft length of Eq.~(\ref{eq:cut}), illustrative. Grey curves are the expected saving at high, medium, and low acceptance, colored lines the verification time from (a), and stars the chosen draft length $k^*$ with the largest gap.}
\label{fig:motivation}\label{fig:verifycost}
\end{figure}

\begin{algorithm}[t]
\caption{Adaptive draft length for one engine step.}
\label{alg:vb}
\begin{algorithmic}[1]
\REQUIRE step $S$ after vLLM's schedule; probed $L_B$, $A_B$, $s_B$, tile edges $\Tedges$; class ratios $\rho$; acceptance $a_i(\cdot)$; guard $\gamma$
\STATE $\mathcal I\gets$ requests of $S$ with proposed drafts $d_i$
\IF{warm-up step}
  \STATE $k_i\gets d_i$ for all $i\in\mathcal I$ \COMMENT{as proposed}
\ELSE
  \FORALL{$i\in\mathcal I$}
    \STATE $f_i\gets$ free draft tokens; $k_i\gets\arg\max_{k\in\mathcal K_i} g_i(k)$ \COMMENT{Eq.~(\ref{eq:cut})}
  \ENDFOR
  \IF{Eq.~(\ref{eq:stepcheck}) fails}
    \STATE $\mathbf k\gets\mathbf 0$ \COMMENT{the step's shared time is not covered}
  \ENDIF
  \STATE periodically: extend the most-truncated request to its proposal
\ENDIF
\STATE truncate each draft to $k_i$ \COMMENT{never extended}
\STATE after the step: update $\rho$, $a_i(\cdot)$, and the guard $\gamma$
\end{algorithmic}
\end{algorithm}

Adaptive draft length reduces redundant decoding.
Because a refinement stage reproduces large spans of the response it refines, retrieval-based drafting such as SuffixDecoding~\cite{oliaro2025suffixdecoding} can propose multi-token drafts directly from a suffix tree over the program's context without a draft model.
However, speculative decoding yields net speedup when verifying a draft takes about as long as one decode step~\cite{sadhukhan2025magicdec}.
In reflection, every verified query row attends over the request's shared context, so whether a draft's verification time stays near one decode step depends on the attention architecture, kernel tiling, KV precision, and context length.
In Figure~\ref{fig:verifycost}a, this time stays flat until a query tile fills on grouped-query attention, whereas on latent attention with an FP8 KV cache (\S\ref{sec:design-fp8}) it rises steeply from the first draft.
A draft length that accelerates one deployment can thus slow down another.
We therefore introduce \emph{adaptive draft length}, which predicts the time of multi-token verification on the target deployment and lets each request verify only the draft tokens that repay their verification time.

\para{Step time measured on the deployment.}
We decompose the execution time of a verification step into three terms: a context-independent time $L_B(K)$ for a batch of $B$ requests verifying $K$ total draft tokens, a per-context-token attention time $A_B(n)$ for each request verifying $n=1{+}k_i$ query rows, and, whenever $K>0$, a switching overhead $s_B$ per context token paid by non-drafting requests.
A step $S$ in which request $i$ verifies $k_i$ draft tokens over $c_i$ context tokens thus has the predicted time
\begin{equation}
\begin{split}
\hat T(S)={}&L_B(K)+\textstyle\sum_{i}c_iA_B(1{+}k_i)\\
&+\mathbf 1[K{>}0]\,s_B\textstyle\sum_{j:k_j=0}c_j .
\end{split}
\label{eq:stepcost}
\end{equation}
We measure these terms with a one-time probe on the deployment's engine across forced draft lengths and store them as a step-time table (Appendix~\ref{app:vb}).
The table preserves the discrete time jumps at the tile edges $\Tedges$, where an added query row opens a new query tile, which time models linear in verified query rows~\cite{liu2024turbospec,ziashahabi2026aspire} smooth away, and an online measured-to-predicted ratio $\rho$ per step class keeps these predicted times calibrated at runtime.

\para{Draft value and decision.}
In a concurrent reflection batch, requests differ in their context lengths $c_i$ and in how heavily they copy earlier outputs, so the draft length that pays off differs across requests.
Because speculative decoding preserves the output distribution, each accepted draft token saves its request one decode token worth $\tau_i=L_B(0)/B+c_iA_B(1)$.
With $a_i(j)$ denoting the probability that request $i$'s first $j$ draft tokens are all accepted, calibrated online per match-score bin and draft position without stage labels, verifying $k$ draft tokens for request $i$ yields an expected net saving of
\begin{equation}
g_i(k)=\tau_i\sum_{j\le k}a_i(j)-\rho\,c_i\big[A_B(1{+}k)-A_B(1)\big].
\label{eq:cut}
\end{equation}
We truncate each request's proposal $d_i$ to the $k_i$ maximizing $g_i(k)$ over $\mathcal K_i=\{f_i\}\cup\{e{-}1:e\in\Tedges,f_i{+}1<e\le d_i\}\cup\{d_i\}$, which comprises its free draft tokens $f_i$ that add negligible attention time, the positions just before each tile edge, and the full proposal $d_i$.
Requests in the same step thus verify different draft lengths matched to their acceptance and context length, as Figure~\ref{fig:verifycost}b illustrates.
Because the added context-independent time $\Delta L_B$ and the switching overhead are incurred by the step as a whole, we verify in step $S$ only when the per-request gains together cover this shared overhead,
\begin{equation}
\textstyle\sum_i g_i(k_i)>\gamma\rho\big[\Delta L_B+s_B\sum_{j:k_j=0}c_j\big],
\label{eq:stepcheck}
\end{equation}
where a guard $\gamma\ge1$ grows whenever recent verified steps lose net time, bounding how long any misprediction can persist.

Algorithm~\ref{alg:vb} summarizes this procedure.
It only truncates proposed drafts, so under the standard acceptance rule~\cite{leviathan2023fast} outputs preserve the exact target distribution, and because the probe runs per KV precision, quantizing the KV cache (\S\ref{sec:design-fp8}) changes only the predicted verification time, not the policy.

\subsection{Locality-Aware Prefill--Decode Disaggregation}\label{sec:design-pd}\label{sec:motivation-pd}

\begin{algorithm}[t]
\caption{Stage placement in one dispatcher pass, where $h$ is the stage's home.}
\label{alg:place}
\begin{algorithmic}[1]
\REQUIRE engines $\Pset\cup\Dset$, calibrated predicted times, whole-program KV reservations, stage queue
\FOR[later stages first, by critical path in the tail]{each queued stage}
  \STATE first stage: $\mathcal O\gets$ via each $e\in\Pset$ $\cup$ on each $e\in\Dset$
  \STATE later stage: $\mathcal O\gets$ on $h$ $\cup$ via each $e\in\Pset$
  \STATE predict each option's time: prefill, pull, transfers in flight, budget wait
  \STATE close $o$ if its home cannot reserve the KV peak, or if $o$ leaves $h$ but starts decoding later
  \STATE $o^\star\gets\arg\min_o\Phi(\Delta_o)$ \COMMENT{Eq.~(\ref{eq:phi}), earliest finish in the tail}
  \STATE commit $o^\star$: reserve, book prefill and transfers
\ENDFOR
\end{algorithmic}
\end{algorithm}

Locality-aware P/D extends context reuse across instances, removing redundant prefill under P/D disaggregation.
Standard P/D disaggregation separates prompt processing and token generation onto dedicated instances under the assumption that each request prefills once from scratch~\cite{zhong2024distserve,patel2024splitwise}.
In a reflection program, a later stage's matched prefix $H$ already resides on the decode instance where its predecessor finished, and only its short append $\ell$ is new.
Routing each later stage back to a prefill instance as an independent request either recomputes $H$ or ships large KV states back and forth.
Prefilling $\ell$ directly on the decode instance preserves this locality but slows active decoding, so we bind each program to a \emph{home} decode instance, place stages across instances to minimize projected batch makespan, and bound in-place prefill on decode instances through a relative decode-latency budget $\delta$.

\para{Home decode instance and dispatch.}
We assign each program a home decode instance $h$ that retains its KV state across stages.
Before the first stage executes, $h$ reserves the peak KV footprint of the program's declared stage plan, extending the retention hierarchy of \S\ref{sec:design-inherit} to the full reflection program, and holds each finished stage's blocks until its successor emits its first token.
To prevent role starvation across stages, we let instances take work of the other role~\cite{wu2025arrow}.
Building on per-turn prefill placement for multi-round inference~\cite{he2026efficient}, a later stage prefills either in place on its home $h$ or on a prefill instance, while decode instances with spare budget may also prefill first stages.
When a prefill instance runs a later stage, it pulls only the matched prefix beyond its own cache hit from $h$ via bidirectional KV transfer~\cite{nadampalli2026bidirectional}, and $h$ reads back only the newly computed blocks.
Because total cost on a fixed batch is proportional to makespan, the dispatcher assigns each queued stage to the option minimizing the projected makespan
\begin{equation}
\Phi(\Delta)=\max\bigl(\max_e(T_e+\Delta_e),\ \Psi\bigr),
\label{eq:phi}
\end{equation}
where $T_e$ is engine $e$'s committed load, $\Delta_e$ is the option's incremental load, and $\Psi$ is the water-filling level at which all instances jointly absorb the remaining unplaced prefill.
A later stage leaves its home $h$ only if offloading starts its decoding no later than running in place, making KV locality the default (Algorithm~\ref{alg:place}, Appendix~\ref{app:pd}).

\para{Relative decode-latency budget.}
Because prefilling on a decode instance slows every request that instance is decoding, we regulate in-place prefill on each decode instance through a sliding-window balance over the steps of the last $W$ seconds,
\begin{equation}
\Omega=\delta\textstyle\sum_s b_sp_s-\sum_s b_sx_s ,
\label{eq:balance}
\end{equation}
where step $s$ decodes $b_s$ requests in predicted pure-decode time $p_s$, verification included, and spends $x_s$ extra time on prefill.
Critical-path appends $\ell$ execute whenever $\Omega\ge0$, first-stage chunks that a decode instance prefills spend only the positive balance available, and the prefill granted in a single step is capped at $\cstep=\eta\delta W$ for a step share $\eta$.
\begin{proposition}\label{prop:budget}
In every window that ends at a grant, the token-weighted mean decode slowdown $\sum_sb_s(p_s+x_s)/\sum_sb_sp_s$ is at most $1+\delta$ plus one step cap per decoding request relative to the window's decode work, except for liveness steps that run one block to guarantee progress and for a prompt's last tokens, as Appendix~\ref{app:pd} proves.
\end{proposition}
Bounding prefill relative to pure decode work gives $\delta$ the same meaning on every model and GPU.
Setting $\delta=0$ restricts prefill to prefill instances, $\delta=\infty$ allows unconstrained in-place prefill, and sweeping $\delta$ traces the trade-off between cost and decode latency.

\subsection{KV Cache Quantization in Agentic Reflection}\label{sec:design-fp8}

Because context reuse (\S\ref{sec:design-inherit}) and home decode instances (\S\ref{sec:design-pd}) keep active contexts in GPU memory between stages, the capacity of the KV pool bounds how many reflection programs run concurrently.
Quantizing the KV cache relaxes this bound~\cite{hooper2024kvquant}, and in reflection its gain depends on when blocks are quantized and how fast they are read.
Because a held block is re-read by every later stage as part of its matched prefix, quantization must preserve every token position and fix its precision at write time, since demoting a block after prefill cannot lower peak memory.
On the read path, every decode and verification step attends over the shared context through the quantized cache.
Since every step trades the bytes it saves against its dequantization time, formats with costly dequantization, such as TurboQuant~\cite{zandieh2026turboquant}, can cancel the concurrency gain (Appendix~\ref{app:kernels}).
During verification, the KV precision also selects the attention kernel for multi-row queries, shifting the verification time curve and adding a switching overhead on some backends, as Figure~\ref{fig:verifycost}a and Appendix~\ref{app:vb} show.

We therefore treat the KV precision as a deployment parameter decoupled from the scheduling and speculative decoding policies, so only the pool capacity and the predicted times calibrated on the deployment depend on it, and the probe of \S\ref{sec:design-spec} re-measures $L_B$, $A_B$, and $s_B$ on the quantized path when it changes.
Lower-bit formats such as 4-bit~\cite{chakrabarti2026ultraquant} or 2-bit~\cite{liu2024kivi} quantization thus drop in once their read paths become fast enough.
We instantiate this component with write-time FP8 KV quantization~\cite{micikevicius2022fp8,kubler2026state} and unchanged weights, which current kernels read natively, halving the memory of each held context, while precision-aware verification keeps speculative decoding compatible with FP8.

\subsection{Deployment Calibration and Composition}\label{sec:design-calib}\label{sec:design-compose}\label{sec:impl}

We calibrate every time model on the target deployment and bind it to the engine configuration, so \sys runs across architectures and GPUs without per-model tuning (Appendix~\ref{app:rules}).
At start-up, we derive the concurrency limit from the measured KV pool and one program's peak footprint, counting held blocks and recurrent states, and run the verification probe and the P/D time fit once per deployment, while per-class ratios $\rho$ keep predicted times calibrated online.
At runtime, all components share three accounting rules: held and reserved blocks never count as free in admission or whole-program KV reservation, verification is booked as decode work $p_s$ without drawing from $\delta$, and one matched-prefix rule governs both local cache hits and incremental P/D pulls.
We implement \sys on vLLM~V1~\cite{vllmteam2025vllm} through scheduler hooks over its block allocator, kernels, and NIXL KV connector~\cite{nvidia2025nixl}.

\renewcommand{\dbltopfraction}{0.85}  %
\section{Evaluation}\label{sec:eval}

\begin{table}[t]
\caption{\textbf{Main results on colocated engines} (three-stage). Four colocated engines on 4$\times$H200, and \kimi as one TP4 engine on 4$\times$B200 with NVFP4 weights. Parentheses give the cost reduction relative to \vllm, computed from unrounded costs.}
\label{tab:nopd}
\centering
\newcommand{\hd}[1]{\begin{tabular}[b]{@{}c@{}}#1\end{tabular}}
\resizebox{\linewidth}{!}{%
\begin{tabular}{@{}llrrr@{}}
\toprule
 & & \multicolumn{3}{c}{Cost (\$/1M)\,\lo} \\
\cmidrule(l){3-5}
Model & Context & \vllm & \hd{\vllmfull\\w/o P/D} & \hd{\ours\\\textbf{w/o P/D}} \\
\midrule
\glm & 128k & \scnd{0.373} & 0.390 & \best{0.208} (1.79$\times$) \\
 & 32k & \scnd{0.229} & 0.259 & \best{0.173} (1.33$\times$) \\
\qdense & 128k & 0.418 & \scnd{0.310} & \best{0.140} (2.99$\times$) \\
 & 32k & 0.273 & \scnd{0.163} & \best{0.0878} (3.11$\times$) \\
\qhybrid & 128k & \scnd{0.357} & 0.363 & \best{0.165} (2.17$\times$) \\
 & 32k & 0.323 & \scnd{0.243} & \best{0.175} (1.84$\times$) \\
\midrule
\kimi & 128k & 2.026 & \scnd{1.371} & \best{0.785} (2.58$\times$) \\
 & 32k & 1.624 & \scnd{1.277} & \best{0.938} (1.73$\times$) \\
\bottomrule
\end{tabular}}
\end{table}

\begin{table*}[t]
\caption{\textbf{Main results with disaggregation} (three-stage, 4$\times$H200). \sys runs 2P2D with $\delta=1$, \vllmfull runs its cheapest split, and \vllm runs four colocated engines.}
\label{tab:main}
\centering
\footnotesize
\setlength{\tabcolsep}{3.5pt}
\resizebox{\textwidth}{!}{%
\begin{tabular}{@{}llrrrrrrrrr@{}}
\toprule
 & & \multicolumn{3}{c}{Cost (\$/1M)\,\lo} & \multicolumn{3}{c}{Decode latency (ms/token)\,\lo} & \multicolumn{3}{c}{End-to-end (s)\,\lo} \\
\cmidrule(lr){3-5}\cmidrule(lr){6-8}\cmidrule(l){9-11}
Model & Context & \vllm & \vllmfull & \ours & \vllm & \vllmfull & \ours & \vllm & \vllmfull & \ours \\
\midrule
\glm & 128k & \scnd{0.373} & 0.516 & \best{0.244} & 225 & \best{42.5} & \scnd{141} & \scnd{1{,}756} & 2{,}233 & \best{859} \\
 & 32k & \scnd{0.229} & 0.400 & \best{0.179} & \best{149} & \scnd{167} & 172 & \scnd{1{,}024} & 1{,}718 & \best{658} \\
\qdense & 128k & \scnd{0.418} & 0.420 & \best{0.154} & 99 & \best{7.3} & \scnd{23.7} & 929 & \scnd{857} & \best{245} \\
 & 32k & 0.273 & \scnd{0.213} & \best{0.101} & 86 & \scnd{29.9} & \best{25.5} & 580 & \scnd{440} & \best{159} \\
\qhybrid & 128k & \scnd{0.357} & 0.448 & \best{0.203} & 137 & \best{14.9} & \scnd{26.5} & \scnd{1{,}014} & 1{,}129 & \best{375} \\
 & 32k & 0.323 & \scnd{0.309} & \best{0.213} & 96 & \best{24.6} & \scnd{27.2} & 476 & \scnd{428} & \best{211} \\
\bottomrule
\end{tabular}}
\end{table*}

\subsection{Benchmark and Metrics}\label{sec:eval-bench}

\para{Benchmark.}
We evaluate \sys on LongBench-Internal, an auxiliary agentic benchmark that complements LongBench-v2~\cite{bai2025longbench} with multimodal data and with tasks built on its documents that are closer to industrial agentic scenarios, its text and multimodal parts sharing one reflection structure and set of stage instructions (Appendix~\ref{app:bench}).
In its text part, each multi-domain task becomes a self-reflection program in which the model writes an evidence report judged against four goal criteria over a document middle-truncated to 32k or 128k tokens.
Its multimodal part has 117 video-editing tasks, and each run draws 12--48 of them with up to 240k vision tokens per task.
To assess performance, we also run the public RULER~\cite{hsieh2024ruler} and LongBench-v2 as the same three-stage reflection programs, with each benchmark's own prompt as the generation stage.

\para{Metrics.}
Cost, our primary metric, is the GPU rental cost of processing one million input and output tokens at an on-demand GPU-hour price; on a fixed workload and node, it is proportional to the batch makespan (Appendix~\ref{app:setup}).
We report cost reduction as the ratio of a baseline's cost to \sys's cost.
We also report mean program end-to-end (E2E) latency, from a program's submission to the end of its final stage, and decode latency, the token-weighted mean time per output token over decode steps, in ms/token.
To assess KV cache quantization, we compare task performance, response format validity, and output agreement between FP8 and BF16 KV caches on RULER, LongBench-v2, and LongBench-Internal (Appendix~\ref{app:quality}).
In all tables, bold marks the best value and underline the second best.

\subsection{Implementation Details}\label{sec:eval-setup}

\para{Models and hardware.}
We evaluate three architecture families with BF16 weights on one node of $G=4$ H200 GPUs: the mixture-of-experts model \glm with latent attention, the dense model \qdense with grouped-query attention, and the hybrid model \qhybrid with Gated DeltaNet layers.
We also run \kimi as one 4-way tensor-parallel (TP4) engine on 4$\times$B200 with NVFP4 weights and an FP8 KV cache, without disaggregation, and Table~\ref{tab:ablation} adds an RTX PRO 6000 deployment.

\para{Workload.}
Each workload is an offline batch of three-stage reflection programs at 32k or 128k tokens, in which one model runs the generation, feedback, and refinement stages.
A colocated system runs four independent engines, one per GPU, each with $N$ programs, where $N$ is about 1.5 times the FP8 concurrency limit so that every system queues, and each stage emits a fixed number of tokens set from natural-length runs (Appendix~\ref{app:setup}).

\para{Baselines.}
Our main baseline, \emph{\vllm}, runs vLLM~V1 with prefix caching, first-come-first-served (FCFS) scheduling, and a BF16 KV cache on four colocated engines.
\emph{\vllmfull} adds vLLM's own SuffixDecoding, an FP8 KV cache, and standard P/D placement, and \emph{\vllmfullnopd} is the same system without disaggregation.
Both keep vLLM's default FCFS scheduling; admitting successors first is part of context reuse (\S\ref{sec:design-inherit}).
\sys runs all four components on one fixed 2P2D split, two prefill and two decode instances, with $\delta=1$, and \sysnopd runs on colocated engines.
Under disaggregation, \vllmfull and \emph{\nativepd}, which runs our engines with standard P/D disaggregation, each use their cheapest split.
All systems run the same kernel ports and variable-length verification paths (Appendix~\ref{app:kernels}), and \vllmfullnopd and \sysnopd also share the KV precision, draft cap, and concurrency limit, differing only in context reuse and adaptive draft length.

\subsection{Main Results}\label{sec:eval-e2e}

\begin{figure*}[t]
\centering
\includegraphics[width=\textwidth]{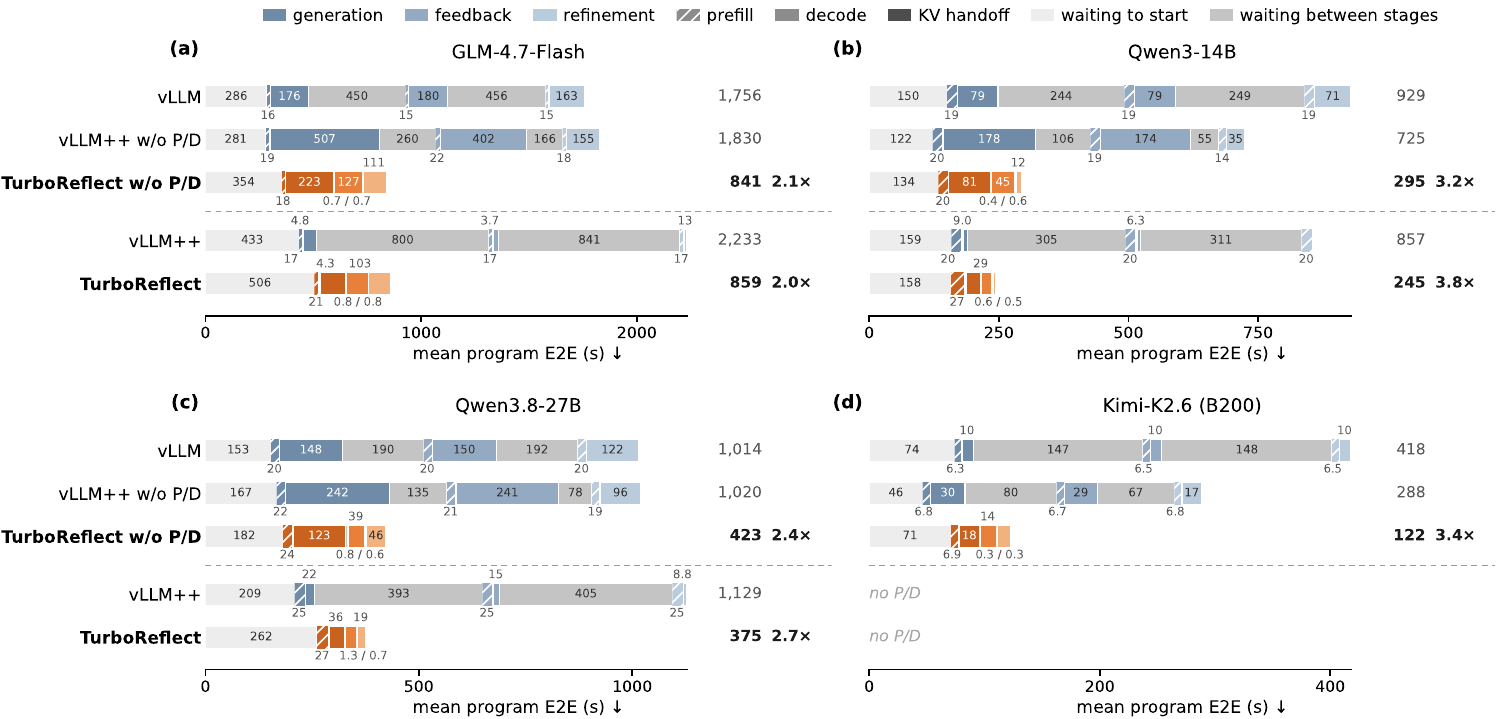}
\caption{\textbf{\sys cuts mean program E2E latency by 2.0--3.8$\times$} (128k, 4$\times$H200, and \kimi on 4$\times$B200 without P/D). Mean program E2E latency in seconds, split into the wait before each stage, prefill (hatched), KV handoff, and decode, with the mean and its reduction relative to \vllm on the right.}
\label{fig:e2e}
\end{figure*}

\begin{figure*}[t]
\centering
\includegraphics[width=\textwidth]{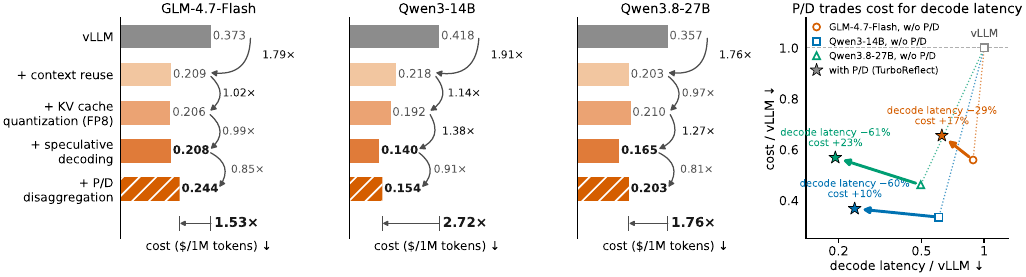}
\caption{\textbf{Component ablation} (128k, 4$\times$H200). Left: components added one at a time to \vllm, giving \sysnopd after speculative decoding with adaptive draft length and \sys after locality-aware P/D, with the cost reduction of each step. Right: cost and decode latency of \sysnopd and \sys relative to \vllm.}
\label{fig:ablation-draft}
\end{figure*}

\begin{figure*}[t]
\centering
\includegraphics[width=\textwidth]{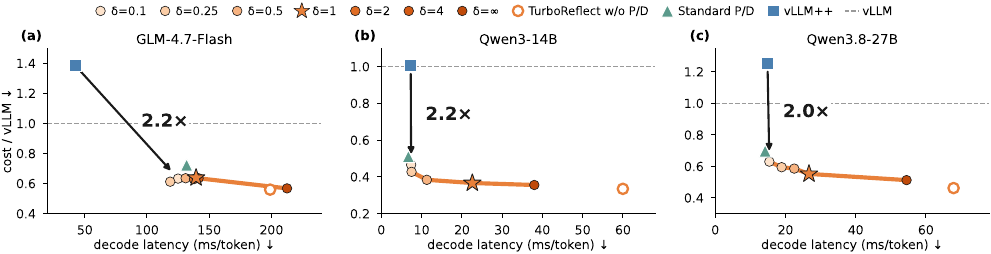}
\caption{\textbf{The budget $\delta$ trades cost for decode latency} (128k, 4$\times$H200, 2P2D). Measured cost against decode latency as $\delta$ sweeps from 0.1 to $\infty$, with the star at $\delta=1$. Arrows give the cost of \vllmfull at its cheapest split relative to \sys at $\delta=0.1$.}
\label{fig:pd}
\end{figure*}

\begin{table}[t]
\caption{\textbf{Multimodal reflection on video editing} (three-stage). \qhybrid runs one batch of 24 tasks on one H200, or 48 tasks on 4$\times$H200 under P/D, and \kimi one batch of 12 on 4$\times$B200. We report cost in \$/1M tokens, cost reduction (Red.) relative to \vllm, or to \vllmfull under P/D, and mean program E2E latency in s.}
\label{tab:video}
\centering
\footnotesize
\setlength{\tabcolsep}{5pt}
\begin{tabular}{@{}lrrr@{}}
\toprule
System & Cost\,\lo & Red.\,\hi & E2E (s)\,\lo \\
\midrule
\multicolumn{4}{@{}l}{\emph{\qhybrid, H200}}\\
\vllm & 0.480 & 1$\times$ & 1{,}096 \\
\vllmfullnopd & \scnd{0.438} & \scnd{1.10$\times$} & \scnd{1{,}030} \\
\oursnopd & \best{0.201} & \best{2.39$\times$} & \best{407} \\
\midrule
\multicolumn{4}{@{}l}{\emph{\qhybrid, 4$\times$H200 with P/D}}\\
\vllmfull & 0.775 & 1$\times$ & 688 \\
\ours & \best{0.348} & \best{2.23$\times$} & \best{223} \\
\midrule
\multicolumn{4}{@{}l}{\emph{\kimi, 4$\times$B200}}\\
\vllm & 3.910 & 1$\times$ & 390 \\
\vllmfullnopd & \scnd{3.461} & \scnd{1.13$\times$} & \scnd{364} \\
\oursnopd & \best{2.605} & \best{1.50$\times$} & \best{237} \\
\bottomrule
\end{tabular}
\end{table}

\begin{table}[t]
\caption{\textbf{Performance evaluation on RULER, LongBench-v2, and LongBench-Internal} (H200, three-stage, greedy decoding). Task score, BF16\,$\to$\,FP8 KV, of the initial and refined responses with paired $p$-values; \qhybrid's LongBench-Internal row averages its text and video parts (Appendix~\ref{app:quality}).}
\label{tab:quality-main}
\centering
\resizebox{\linewidth}{!}{%
\begin{tabular}{@{}llccc@{}}
\toprule
Benchmark & Model & Initial\,\hi & Final\,\hi & $p$ \\
\midrule
RULER & \glm & 0.886\,$\to$\,0.881 & 0.860\,$\to$\,0.880 & 0.78\,/\,0.053 \\
 & \qdense & 0.932\,$\to$\,0.922 & 0.901\,$\to$\,0.891 & 0.51\,/\,0.53 \\
 & \qhybrid & 0.972\,$\to$\,0.981 & 0.999\,$\to$\,0.995 & 0.33\,/\,1.0 \\
\midrule
LongBench-v2 & \glm & 30.8\,$\to$\,32.0 & 28.8\,$\to$\,33.6 & 0.33\,/\,0.018 \\
 & \qdense & 33.4\,$\to$\,35.8 & 32.8\,$\to$\,33.8 & 0.096\,/\,0.65 \\
 & \qhybrid & 41.7\,$\to$\,40.6 & 50.3\,$\to$\,46.1 & 0.44\,/\,0.024 \\
\midrule
LongBench- & \glm & 27.5\,$\to$\,25.0 & 26.5\,$\to$\,25.0 & 0.40\,/\,0.73 \\
Internal & \qdense & 30.0\,$\to$\,26.5 & 30.0\,$\to$\,28.0 & 0.34\,/\,0.65 \\
 & \qhybrid & 41.5\,$\to$\,41.5 & 50.1\,$\to$\,50.9 & 0.93\,/\,0.63 \\
\bottomrule
\end{tabular}}
\end{table}

\sys reduces cost by 1.28--3.11$\times$ relative to \vllm and by 1.33--2.73$\times$ relative to \vllmfull, with or without P/D, in every setting of Tables~\ref{tab:nopd}, \ref{tab:main}, and~\ref{tab:video}, and shortens mean program E2E latency by 1.6--3.8$\times$ on the text tasks, while preserving overall task performance.

\para{Colocated engines.}
On colocated engines, \sysnopd has the lowest cost in every setting of Table~\ref{tab:nopd}: it reduces cost by 1.33--3.11$\times$ relative to \vllm and by 1.36--2.22$\times$ relative to \vllmfullnopd.
On \glm, enabling vLLM's native SuffixDecoding and FP8 KV cache in \vllmfullnopd raises cost above \vllm at both context lengths.
At 128k, \sysnopd reduces cost by 1.79$\times$ relative to \vllm and by 1.87$\times$ relative to \vllmfullnopd; the latter gain comes from context reuse and adaptive draft length alone.
On H200, later stages under \sysnopd reuse 99--100\% of their matched prefix, against 6--39\% under \vllmfullnopd, which recomputes the rest.

\para{Disaggregation.}
Under disaggregation on the same four GPUs, \sys has the lowest cost in every setting of Table~\ref{tab:main} with one fixed 2P2D configuration and $\delta=1$.
It reduces cost by 1.28--2.72$\times$ relative to \vllm and by 1.45--2.73$\times$ relative to \vllmfull at its cheapest split (2.11--2.73$\times$ at 128k).
It lowers decode latency by up to 5.2$\times$ relative to \vllm, and on \qdense at 32k it improves both cost and decode latency over \vllmfull.
With $\delta=0.1$, it matches the decode latency of \vllmfull on \qdense and \qhybrid within 0.5\,ms/token at 2.0--2.2$\times$ lower cost (Figure~\ref{fig:pd}).
Disaggregation mainly shortens the tail of decode latency: the p99 decode latency over 10\,s windows falls from 3{,}079\,ms/token under \sysnopd to 146\,ms/token under \sys on \qdense, and from 2{,}629 to 454\,ms/token on \glm (Appendix~\ref{app:pd}).

\para{End-to-end latency.}
At 128k (Figure~\ref{fig:e2e}), each later stage under \vllm waits 147--454\,s in the queue and prefills its shared context again.
\sys cuts the inter-stage wait to a few seconds and prefills only the append $\ell$, in 0.3--1.3\,s, which shortens a program's E2E latency by 2.0--3.8$\times$ relative to \vllm and by 2.6--3.5$\times$ relative to \vllmfull (all settings: Appendix~\ref{app:supp}).

\para{Generality.}\label{sec:eval-other}\label{sec:eval-kimi}
On \kimi, a mixture-of-experts model with 1T parameters, \sysnopd reduces cost by 2.58$\times$ and E2E latency by 3.4$\times$ relative to \vllm at 128k.
On video editing with up to 240k vision tokens per program, \sysnopd reduces cost by 2.39$\times$ on \qhybrid and by 1.50$\times$ on \kimi, and under disaggregation \sys reduces cost by 2.23$\times$ and E2E latency by 3.1$\times$ relative to \vllmfull (Table~\ref{tab:video}).
With three reflection rounds, \sysnopd reduces the cost of three-stage programs by up to 6.06$\times$ relative to \vllm, because each added round costs 8--39\% of a single-round program under \sysnopd, against 68--69\% under \vllm (Appendix~\ref{app:shapes}).

\para{Performance.}\label{sec:eval-quality}
Context reuse is exact and speculative decoding preserves the target distribution, so KV cache quantization is the only change to what the model computes.
Table~\ref{tab:quality-main} shows that FP8 KV preserves overall task performance on RULER, LongBench-v2, and LongBench-Internal.
Appendix~\ref{app:quality} gives the full evaluation.

\subsection{Ablation Study}\label{sec:eval-breakdown}\label{sec:eval-vb}

\begin{figure}[t]
\centering
\includegraphics[width=\linewidth]{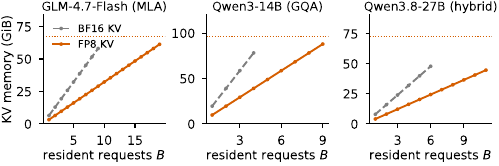}
\caption{\textbf{An FP8 KV cache halves the KV memory of each request} (128k, H200). Measured KV memory of $B$ resident requests against the KV pool (dotted), each line ending at the concurrency limit.}
\label{fig:fp8}
\end{figure}

\begin{table}[t]
\caption{\textbf{Adaptive draft length matches or beats every other policy on every deployment} (128k, context reuse on). Cost relative to adaptive draft length. None: no drafting; Native: SuffixDecoding's own draft length; Best static: the cheapest fixed draft cap tried (draft tokens in parentheses). Verification kernels: Triton MLA (\glm), FlashInfer MLA (\kimi), FlashAttention-3 (\qdense).}
\label{tab:ablation}\label{tab:vb}
\centering
\footnotesize
\setlength{\tabcolsep}{2.5pt}
\resizebox{\linewidth}{!}{%
\begin{tabular}{@{}llrrrr@{}}
\toprule
Model & GPU, KV & None & Best static & Native & \textbf{Adaptive}\\
\midrule
\glm & H200, BF16 & 1.32 & 1.07\,(2) & \scnd{1.05} & \best{1.00}\\
 & PRO 6000, BF16 & 1.42 & \scnd{1.03}\,(5) & 1.05 & \best{1.00}\\
\kimi & B200, FP8 & \scnd{1.02} & 1.05\,(2) & 1.13 & \best{1.00}\\
\qdense & H200, BF16 & 1.49 & 1.19\,(1) & \best{1.00} & \best{1.00}\\
\bottomrule
\end{tabular}}
\end{table}

\para{Components.}
Figure~\ref{fig:ablation-draft} adds the components one at a time at 128k.
Context reuse, which removes redundant prefill, lowers cost by 1.76--1.91$\times$ on its own, most of the total reduction on every model.
KV cache quantization, which lets more programs run at once, lowers cost by up to a further 12\%.
Speculative decoding with adaptive draft length, which reduces redundant decoding, gives the largest further gain on grouped-query and hybrid attention, raising the total reduction to 2.99$\times$ on \qdense and 2.17$\times$ on \qhybrid.
Locality-aware P/D adds 10--23\% cost but cuts decode latency by 29--61\%; \sys stays 1.53--2.72$\times$ cheaper than \vllm.

\para{Adaptive draft length (\S\ref{sec:design-spec}).}
On the four deployments of Table~\ref{tab:ablation}, adaptive draft length is the cheapest policy or tied, while each other policy costs 13--49\% more than it on at least one: no drafting up to 1.49$\times$, the best static draft cap up to 1.19$\times$, and native drafting up to 1.13$\times$.
On \qdense, whose FlashAttention-3 kernel verifies draft tokens in nearly constant time, native drafting ties with adaptive draft length.
On latent attention, where each verified token adds time, native drafting costs 1.05--1.13$\times$ as much as adaptive draft length and on \kimi costs more than not drafting.
The best static cap changes with the deployment, from two draft tokens for \glm on H200 to five on the RTX PRO 6000, whereas adaptive draft length needs no such tuning.
With an FP8 KV cache on H200, verification on \glm's latent attention is slower (Figure~\ref{fig:verifycost}a): native drafting costs 25\% more than not drafting, while adaptive draft length, probed under FP8, keeps only 2\% of draft tokens and stays within 1.3\% of not drafting.
In the same setting on \qdense and \qhybrid, it keeps 93--99\% of the draft tokens and lowers cost by 1.38$\times$ and 1.27$\times$ relative to not drafting, so precision-aware verification keeps speculative decoding effective across KV precisions.

\para{Locality-aware P/D and $\delta$ (\S\ref{sec:design-pd}).}\label{sec:eval-pd}
\sys needs no P/D split tuned to the workload (Figure~\ref{fig:pd-splits}, Appendix~\ref{app:pd}).
Its cost varies within 1.08--1.18$\times$ across splits, against 1.9--2.9$\times$ for \nativepd and \vllmfull, and even its most expensive split is cheaper than either baseline's cheapest.
Locality-aware P/D runs 85--97\% of later stages where their context already resides, so they prefill only $\ell$.
Figure~\ref{fig:pd} traces the cost--decode-latency curve that $\delta$ spans: every $\delta$ keeps \sys 1.53--2.81$\times$ cheaper than \vllm, and on \qdense $\delta$ moves decode latency from 7.4 to 38\,ms/token.
At no higher decode latency, \sys costs 16--25\% less than \nativepd's cheapest split on all models.

\para{KV cache quantization (\S\ref{sec:design-fp8}).}
An FP8 KV cache halves the KV memory each request holds, so about twice as many requests fit in the KV pool (Figure~\ref{fig:fp8}).
When the KV pool limits concurrency, this capacity lowers cost: at 32k without drafting, FP8 cuts the cost of context reuse alone by 1.29$\times$ on \qdense, 1.15$\times$ on \qhybrid, and 1.06$\times$ on \glm.

\para{Context reuse and overheads (\S\ref{sec:design-inherit}).}\label{sec:eval-overhead}
Every hold with a successor is consumed by it and none yields under pressure, so later stages prefill only $\ell$ (Table~\ref{tab:mech}).
\sys adds little overhead: held blocks occupy 0.45--0.88\% of the KV pool's capacity over time, admission adds under 1\,ms of wait, and the probe takes 5--21 GPU-minutes once per deployment (Appendix~\ref{app:calib}).

\section{Conclusion}\label{sec:concl}

We present \sys, a training-free, model-agnostic system that accelerates each agentic reflection program as one unit, addressing redundant prefill with program-level context reuse and locality-aware P/D disaggregation and redundant decoding with adaptive draft length under KV cache quantization.
Across attention architectures, modalities, and GPUs, \sys substantially reduces the cost and end-to-end latency of agentic reflection relative to \vllm while preserving overall task performance.
Making the program, not the request, the unit of inference exposes the structure that agentic workloads share.

\para{Limitations and future work.}
We evaluate chain-structured reflection programs run by one model, and have not yet evaluated workflows with separate judge models or tool and environment feedback, nor optimized \sys for online or multi-user deployment with per-request latency targets.
We will extend \sys to these workflows and optimize it for online and multi-user deployment.

\bibliography{refs}
\bibliographystyle{mlsys2025}

\section*{AI Usage Disclosure}
The core ideas, system architecture, theoretical formulations, and experimental designs in this work were developed independently by the authors.
We used Anthropic's Claude models (chiefly Claude Opus 5.5 and Claude 3.5 Sonnet, accessed via Claude Code) and Google's Gemini as assistive tools for literature exploration, code completion, cluster monitoring, LLM-as-a-judge evaluation, and text polishing under the authors' supervision and editorial control.

\para{Ideation and literature.}
The authors independently conceived the problem formulation, theoretical principles, and mathematical models (including all cost formulations, makespan projections, and Proposition~1).
AI models were not involved in any theoretical derivation or algorithm design.
Claude and Gemini were used to assist in literature exploration across specific topics (including cross-call KV cache management, adaptive speculative decoding, and prefill--decode disaggregation).
The authors read every cited paper in full, verified that each citation accurately supports the corresponding claim, and checked all bibliographic metadata and complete author lists in \texttt{refs.bib}.

\para{Experiment design and code.}
The system architecture, scheduling state machines, and core algorithms were designed and primarily implemented by the authors.
For modular components, the authors provided precise interface specifications, type signatures, or pseudocode, with Claude Code assisting in boilerplate completion and local refactoring.
For kernel integration, the authors identified root causes and directed Claude Code in porting upstream patches and resolving bugs.
The experiment matrix and configurations were designed by the authors.
Claude Code assisted in modifying peripheral run scripts (e.g., configuring specific ablation variants) and served as a monitoring tool to notify the authors of cluster job states (queue start, completion, and resource errors).

\para{Data and evaluation.}
Evaluation programs for RULER and LongBench-v2 were generated deterministically from public releases using author-written scripts.
The reflection task schema, stage instructions, rubrics, and seed exemplars were designed entirely by the authors.
For the multimodal benchmark, the authors collected and processed the underlying footage and session transcripts.
Claude Code assisted in formatting the 117 video-editing task specifications from the author-provided exemplars, with all generated specifications verified by the authors.
In the output-quality evaluation on video tasks, Claude Opus 5.5 served as an automated evaluator to judge each goal criterion against transcripts and sampled frames, blind to KV dtype and stage (Appendix~\ref{app:quality}); all other benchmark tasks used deterministic rule-based matching.

\para{Analysis, writing, and references.}
The authors manually wrote the first drafts of all sections from scratch.
Claude Code and Gemini were used under the authors' supervision to assist in editing: polishing prose, shortening sentences, formatting LaTeX tables and figures, and cross-checking numbers in the text against raw run records.
For plotting, the authors specified the exact data sources, metrics, and chart layouts, with Claude Code generating the matplotlib rendering scripts.
BibTeX entries were cleaned and formatted with AI assistance, with final author lists and publication details verified by the authors against primary sources.

The authors reviewed and verified all AI-assisted code, data, and text, and take full responsibility for the content, correctness, and originality of this paper.

\clearpage
\appendix
\onecolumn
\raggedbottom
\setcounter{topnumber}{4}\setcounter{dbltopnumber}{3}\setcounter{totalnumber}{6}
\renewcommand{\topfraction}{0.9}\renewcommand{\dbltopfraction}{0.9}\renewcommand{\textfraction}{0.06}
\renewcommand{\floatpagefraction}{0.75}\renewcommand{\dblfloatpagefraction}{0.75}
\section{Setup Details}\label{app:setup}

\para{Load and output length.}
Each engine runs $N$ programs, the same for every system, frozen before the runs at $\lceil1.5\times$ the concurrency limit$\rceil$ estimated from the KV pool measured with an FP8 KV cache and one program's peak (1.5--1.6$\times$ the deployed limit), so every system queues and all run under comparable pressure; LongBench-Internal (video) is a separate batch of 24 tasks, mixed across short, medium and long videos (8 each), run on one H200 engine.
Every stage emits $O$ tokens with end-of-sequence ignored, so every system does identical work; $O$ is set from natural-EOS runs on LongBench-Internal (text): 768 for \glm and \qdense, 1,024 for \qhybrid.
Thinking is off.
\kimi~\cite{moonshot2026kimik26} runs the same code as one TP4 engine on 4$\times$B200 with NVFP4 weights~\cite{nvidia2026kimik26nvfp4} and an FP8 KV cache (a BF16 KV cache for \vllm), with $N=\max(\lceil1.5c\rceil,10)$ for its FP8 concurrency limit $c$; it samples with temperature 0.6 and top-p 0.95. On H200, \qdense and \qhybrid decode greedily and \glm samples at temperature 0.6 and top-p 0.95 with a fixed seed per program.
The grey base of Figure~\ref{fig:headline} runs the generation stage of the same programs alone on each system without P/D.
Table~\ref{tab:setup-full} lists every workload's items, $O$, concurrency limits, $N$, and stage prompt lengths.

\para{Baselines.}
\vllmfullnopd runs \sysnopd's draft cap, tree depth and concurrency limit, and no system keeps a global suffix tree, so the two differ only in policy: first-come-first-served admission against context reuse, native against adaptive draft length.
Every system runs with asynchronous scheduling off, a derived concurrency limit, a fixed prefill chunk of 16,384 tokens and per-program cache salts, and none offloads KV to CPU.
Under disaggregation, \sys runs 2P2D with $\delta=1$ on every model (\S\ref{sec:eval-setup}; $W=10$\,s, token-weighted, step share $\eta=0.5$, not tightened), with drafting and adaptive draft length on every engine that decodes, and \vllmfull runs \vllmfullnopd's engines with vLLM's standard placement.
\vllmfull and \vllmfullnopd run first-come-first-served, vLLM's default: ordering successors first needs the program structure and belongs to context reuse.

\para{Metrics.}
We report the cost per million input and output tokens,
\begin{equation}
\mathrm{Cost}=\frac{G\,p\,T_{\mathrm{makespan}}}{3600}\cdot\frac{10^{6}}{D_{\mathrm{logical}}}\quad[\$/\text{1M tokens}],
\label{eq:cost}
\end{equation}
with $G=4$ and $p=\$7.912$ per GPU-hour (AWS p5en on demand, us-east-1, \$63.296/h over 8 H200s, 2026-10-21; for \kimi's B200 node, $p=\$14.242$, p6-b200 at \$113.933/h over 8); cost is linear in $p$, so ratios do not depend on it (the runs used another H200 cluster).
$T_{\mathrm{makespan}}$ runs from the batch's common release to the last program's final stage, including submission, queueing, successor prompt construction, inference and output handling, and excluding model loading, declared compilation and engine start-up.
$D_{\mathrm{logical}}$ counts the input and output tokens of every call, prefix-cache hits as input and rejected drafts not at all; it differs by at most 5 tokens between systems on one workload, so cost ratios equal makespan ratios.
The four colocated engines share nothing and run identical shards of $N$ programs, so the node runs $4N$ programs, its makespan is one engine's, and its spend and $D_{\mathrm{logical}}$ are four times one engine's; the cost computed per engine with $G=1$ is the same number.
Under P/D, \vllmfull and \sys run $4N$ programs on the same four GPUs.
For a batch of $N_b$ programs, program throughput is $N_b/T_{\mathrm{makespan}}$ and the allocated GPU-seconds per program are $G\,T_{\mathrm{makespan}}/N_b$; for a fixed $N_b$ all three metrics rank systems alike.
Decode latency (DL), the token-weighted mean time per output token while steps decode, is $\DL=\sum_{r,s}(t_s-t'_{r,s})/\sum_{r,s}e_{r,s}$ over every step $s$ in which request $r$ emits $e_{r,s}\ge1$ tokens without prefilling, where $t_s$ is the step's end and $t'_{r,s}$ the end of $r$'s previous emitting step on that engine.
Each cell is a single run unless noted.

\begin{table}[H]
\caption{\textbf{Workloads.} Limit: concurrency limit of \vllm\,/\,\sysnopd. Matched + append: medians over later stages.}
\label{tab:setup-full}
\centering
\scriptsize
\setlength{\tabcolsep}{3.5pt}
\begin{tabular}{@{}llrrcrrrr@{}}
\toprule
 & & & & Limit & & Gen. & Feedback & Refinement \\
Track & Model & Items & $O$ & \vllm\,/\,\sysnopd & $N$ & prompt & matched + append & matched + append \\
\midrule
\multirow{3}{*}{Text, 128k} & \glm & 201 & 768 & 9\,/\,19 & 30 & 126,005 & 125,982 + 967$^\ddagger$ & 126,753 + 842$^\ddagger$ \\
 & \qdense & 205 & 768 & 4\,/\,9 & 14 & 128,199 & 128,169 + 974$^\ddagger$ & 128,940 + 849$^\ddagger$ \\
 & \qhybrid & 207 & 1,024 & 8\,/\,11 & 17 & 129,590 & 129,560 + 1,240 & 130,588 + 1,108 \\
\midrule
\multirow{3}{*}{Text, 32k} & \glm & 388 & 768 & 35\,/\,70 & 111 & 31,616 & 31,593 + 967$^\ddagger$ & 32,364 + 842$^\ddagger$ \\
 & \qdense & 388 & 768 & 17\,/\,34 & 51 & 32,132 & 32,102 + 974$^\ddagger$ & 32,873 + 849$^\ddagger$ \\
 & \qhybrid & 393 & 1,024 & 24\,/\,22 & 33 & 32,568 & 32,538 + 1,240 & 33,566 + 1,108 \\
\midrule
Video & \qhybrid & 47 / 32 / 34 & 1,024 & 4\,/\,7 & 24 & 12k / 71k / 143k & 72,512 + 1,240$^\ddagger$ & 73,336 + 1,108$^\ddagger$ \\
\bottomrule
\end{tabular}

\smallskip
\parbox{\textwidth}{\scriptsize\raggedright
$^\ddagger$Computed for output length $O$ from template constants measured on other runs: feedback matched = generation prompt $-$ 23\,/\,30\,/\,30, append = $O$ + 199\,/\,206\,/\,216; refinement matched = feedback prompt $-$ 196\,/\,203\,/\,212, append = $O$ + 74\,/\,81\,/\,84 (\glm\,/\,\qdense\,/\,\qhybrid tokenizer); the rule reproduces every unmarked cell. On the video row $^\ddagger$ marks the appends only, and the matched prefixes are measured medians.}
\end{table}

Text rows run LongBench-Internal (text) and the video row LongBench-Internal (video).
Every system runs at 99--100\% of its concurrency limit.

\para{Engines and hardware.}
Weights are the BF16 releases of \glm~\cite{glmteam2025glm45}, \qdense~\cite{yang2025qwen3}, and \qhybrid~\cite{qwenteam2026qwen38max}, on the kernel paths of Table~\ref{tab:kernels}.
Engines set \texttt{gpu\_memory\_utilization} to 0.9 and \texttt{max\_model\_len} to 147,456 on LongBench-Internal (text) and to 262,144 for \qhybrid on LongBench-Internal (video).
KV blocks hold 16 tokens, except on \qhybrid, whose blocks are sized by its recurrent state to 784 tokens with a BF16 KV cache and 1,648 with an FP8 KV cache.
With a BF16\,/\,FP8 KV cache the KV pools hold 1.33M\,/\,2.56M tokens on \glm, 0.63M\,/\,1.26M on \qdense, and 1.19M\,/\,2.37M on \qhybrid.
Greedy decoding sets temperature 0, top-k 0, and top-p 1.
\glm's sampling turns top-k off and shares the per-program seed across the program's stages, and the performance evaluation of Appendix~\ref{app:quality} decodes greedily on all three models.
P/D moves KV with NIXL 1.3.1 over UCX between the GPUs of one node, at 65--75\,GB/s in the connector's bring-up test.
Each H200 node has 4$\times$ H200 141\,GB, 48 cores and 96 threads, about 1\,TB of RAM, and CUDA 13.0.

\FloatBarrier
\section{Context Reuse Details}\label{app:inherit}

The prompt template, not the engine, decides where a later stage's matched prefix ends, so the engine holds every block of a finished stage.
One bit per request, whether it has a predecessor, orders successors first; under disaggregation the client declares the program's stage plan.

vLLM's automatic prefix caching (APC)~\cite{vllmteam2025vllm}
assumes that recency predicts reuse. Reflection breaks this: the block most likely to
be read next belongs to a finished stage whose successor is not yet admitted, and under
queueing a new program's prompt evicts it in that gap (\S\ref{sec:motivation-evict}). \sys
keeps APC for block-level reuse and adds per-program retention and admission.

\para{Hold.} Every finished stage keeps all its blocks referenced, prompt and output in
every KV group, under its program's key: the hash of its first block, which carries
the program's cache salt, so only the program's own successor matches it. The hold
ends when a waiting request with that key appears, the unmatched tail returning to vLLM's cache as evictable blocks; when its arrival probability estimate
$\psucc\cdot\hat S(\text{age})$, learned from past holds and their finish-to-arrival
gaps, falls below 0.05 (prior gap 5\,s, Appendix~\ref{app:rules}); or when it yields
under pressure. The engine is not told whether a stage has a successor, so every
finished stage is held under this one rule. Because the release threshold is low, the
learned release age lies in the upper tail of observed gaps: most successors end their
hold by arriving, an observable event, so no per-program return-time prediction is
needed, and the learned estimate mainly decides when to give up a hold whose successor
never comes, a program's last stage. A successor that arrives after its hold was
released reuses what survives of its blocks in vLLM's evictable cache, which
its arrival reservation then pins; expiries and recomputed prefix are reported in
Table~\ref{tab:mech}.

\para{Arrival reservation.} Adapting PEEK's protection of blocks that queued requests
will reuse~\cite{xie2026peek}, \sys pins each waiting successor's current prefix hit
from its arrival until its admission, so that the hold and the arrival reservation together cover the
whole gap. Nothing is predicted: the request has arrived, and its hit is the
allocator's state.

\para{Accounting and headroom.} Held and reserved blocks never count as free. While
anything runs, an admission must also leave room, recomputed every step, for each
running request's current sequence, one decode step per running request including its
draft tokens, and the candidate's own remaining prompt; this covers prompts and the next step, not
full output growth.

\para{Successor-first order.} The boolean selects one of two classes on vLLM's
priority policy: ready successors precede first stages, ties in program order, since
on a fixed set of programs finishing started programs frees their KV and shortens the drain.

\para{Under pressure.} When a running request cannot grow, the hold with the lowest arrival probability estimate
yields first, then an arrival reservation whose request ranks no higher than vLLM's preemption
victim, and only then does vLLM preempt. With nothing running, the headroom check is
skipped, and while the queue head does not fit, one hold or arrival reservation is released per
step, for liveness. Preemptions are reported in Table~\ref{tab:mech}.

\para{Recurrent state.} Hybrid models resume only from materialized recurrent
states~\cite{pan2025marconi,zhang2025jenga}; \sys keeps the boundary states a successor
resumes from through the hold and charges state blocks in
the pool. vLLM's align mode materializes a state only at the ends of prefill chunks,
which it steers onto block boundaries (the prompt's last one included), so reuse is
block-granular: a successor resumes from the deepest such state at or before its
matched prefix and recomputes the rest, which Table~\ref{tab:mech}
reports. For every system, a chunk also ends at the penultimate block boundary
and loaded states are held to request end. Marconi~\cite{pan2025marconi} also checkpoints the state after
a request's last decoded token but scores it against other cache entries for eviction;
here the resume positions are fixed when the predecessor ends, so their states are
pinned and charged instead.

No admission is planned on evicting a held or reserved block, except the liveness
release when nothing runs; admission uses block counts only and is local to the
scheduler's free-block accounting (\S\ref{sec:eval-overhead}). What this section adds is the
accounting rule: held and reserved blocks are never spent on admitting other requests
while anything runs and yield only to running requests' growth, and the same rule
becomes the home's whole-program KV reservation under disaggregation
(\S\ref{sec:design-pd}).

\FloatBarrier
\section{Performance Evaluation under FP8 KV Cache}\label{app:quality}

\begin{table}[H]
\caption{\textbf{FP8 against BF16 KV} (H200, three-stage). Cells: BF16\,$\to$\,FP8. Programs per model and KV precision: RULER 200 and LongBench-v2 503 (32k); LongBench-Internal 200 text (32k) and 48 video. Initial: the generation stage's answer; final: the refinement stage's.}
\label{tab:quality}
\centering\scriptsize
\setlength{\tabcolsep}{4pt}
\begin{tabular}{@{}llccccccc@{}}
\toprule
 & & \multicolumn{3}{c}{Task score\,\hi} & \multicolumn{3}{c}{Format validity (\%)\,\hi} & Agree (\%)\,\hi \\
\cmidrule(lr){3-5}\cmidrule(lr){6-8}\cmidrule(l){9-9}
Benchmark & Model & Initial & Final & $p$ (initial / final) & Initial & Final & Feedback & initial / final \\
\midrule
RULER & \glm & 0.886\,$\to$\,0.881 & 0.860\,$\to$\,0.880 & 0.78 / 0.053 & 100\,$\to$\,100 & 99.5\,$\to$\,100 & 99.5\,$\to$\,99.5 & 87.0 / 75.0 \\
 & \qdense & 0.932\,$\to$\,0.922 & 0.901\,$\to$\,0.891 & 0.51 / 0.53 & 100\,$\to$\,100 & 98.0\,$\to$\,100 & 100\,$\to$\,100 & 71.0 / 63.5 \\
 & \qhybrid & 0.972\,$\to$\,0.981 & 0.999\,$\to$\,0.995 & 0.33 / 1.0 & 100\,$\to$\,100 & 100\,$\to$\,100 & 99.5\,$\to$\,98.0 & 82.5 / 98.0 \\
\midrule
LongBench-v2 & \glm & 30.8\,$\to$\,32.0 & 28.8\,$\to$\,33.6 & 0.33 / 0.018 & 99.4\,$\to$\,99.4 & 99.6\,$\to$\,99.4 & 99.6\,$\to$\,100 & 90.5 / 65.6 \\
 & \qdense & 33.4\,$\to$\,35.8 & 32.8\,$\to$\,33.8 & 0.096 / 0.65 & 99.0\,$\to$\,99.8 & 99.6\,$\to$\,99.2 & 100\,$\to$\,100 & 86.9 / 73.6 \\
 & \qhybrid & 41.7\,$\to$\,40.6 & 50.3\,$\to$\,46.1 & 0.44 / 0.024 & 76.1\,$\to$\,73.8 & 100\,$\to$\,100 & 96.4\,$\to$\,96.2 & 83.5 / 75.9 \\
\midrule
LongBench- & \glm{} (text) & 27.5\,$\to$\,25.0 & 26.5\,$\to$\,25.0 & 0.40 / 0.73 & 92.5\,$\to$\,92.5 & 93.0\,$\to$\,93.5 & 100\,$\to$\,99.5 & 70.0 / 64.0 \\
Internal & \qdense{} (text) & 30.0\,$\to$\,26.5 & 30.0\,$\to$\,28.0 & 0.34 / 0.65 & 95.0\,$\to$\,94.5 & 94.5\,$\to$\,95.0 & 96.5\,$\to$\,95.0 & 58.0 / 56.5 \\
 & \qhybrid{} (text) & 30.5\,$\to$\,32.5 & 37.5\,$\to$\,43.5 & 0.45 / 0.043 & 61.5\,$\to$\,63.0 & 84.5\,$\to$\,86.0 & 96.0\,$\to$\,96.0 & 79.5 / 73.5 \\
 & \qhybrid{} (video) & 52.5\,$\to$\,50.5 & 62.7\,$\to$\,58.3 & 0.61 / 0.20 & 33.3\,$\to$\,29.2 & 56.3\,$\to$\,52.1 & 100\,$\to$\,100 & -- \\
 & \qhybrid{} (mean) & 41.5\,$\to$\,41.5 & 50.1\,$\to$\,50.9 & 0.93 / 0.63 & -- & -- & -- & -- \\
\bottomrule
\end{tabular}
\end{table}

The FP8 KV cache is the one change \sys makes to what the model computes, so we compare it with a BF16 KV cache on RULER, LongBench-v2, and LongBench-Internal with the same programs, greedy decoding, and stop rule; concurrency and block size follow each KV precision's pool, and \glm runs without speculative decoding (Table~\ref{tab:quality}).
Stages stop at their natural end-of-sequence (cap 2,048 tokens), as in deployment; the efficiency runs' fixed output length is only a measurement protocol.
RULER~\cite{hsieh2024ruler} uses four tasks (multi-key and multi-value needle retrieval, variable tracking, common-word extraction; 50 each); LongBench-v2~\cite{bai2025longbench} runs all 503 items with its own zero-shot prompt; and LongBench-Internal runs 200 text programs as evidence reports (Appendix~\ref{app:bench-text}) and 48 video tasks, 16 per vision-token band.

\para{Metrics.}
The task score is RULER's string match on a 0--1 scale, the mean share of gold strings an output contains, or accuracy in percent on LongBench-v2 and LongBench-Internal (text); $p$ is a paired Wilcoxon signed-rank test (RULER) or, for accuracy, an exact McNemar test over programs.
On LongBench-Internal (video) the task score is the share of the 204 goal criteria over the 48 tasks that an edit plan meets, judged by Claude Opus 5.5 blind to KV precision and stage; $p$ is an exact McNemar test over the criteria.
\qhybrid's LongBench-Internal score averages its text accuracy and video pass rate, with an exact paired sign-flip test.
An output is format-valid if the answer can be extracted: the line ``The correct answer is (X)'' for LongBench-v2 and LongBench-Internal (text), at least one item of the task's answer type for RULER, parsable SEGMENT and RUNTIME lines whose segments lie within their clips and sum to the stated runtime within 5\% for LongBench-Internal (video), and the OUTCOME, REASON and NEXT lines for a feedback stage; validity is not correctness.
Top-1 agreement counts programs whose FP8 run gives the same first choice as the BF16 run, two unparsed answers counting as the same; it is not defined for video edit plans, and agreement is not correctness.

\para{Results.}
RULER is the primary check, since all three models solve it well at 32k: no model shows a significant drop, in the initial response or after refinement, and the one borderline difference favors FP8 (\glm final, $p=0.053$).
On LongBench-Internal (text) no model shows a significant drop.
On LongBench-Internal (video) FP8 changes neither pass rate significantly (initial $p=0.61$, final $p=0.20$), and refinement raises the pass rate under both KV precisions, from 52.5 to 62.7\% with BF16 ($p=0.0001$) and from 50.5 to 58.3\% with FP8 ($p=0.005$).
\qhybrid's LongBench-Internal mean moves from 41.5 to 41.5 in the initial response ($p=0.93$) and from 50.1 to 50.9 after refinement ($p=0.63$).
Since greedy decoding is not batch-invariant and the runs of the two KV precisions differ in concurrency, the disagreement is an upper bound on what FP8 alone changes.

\FloatBarrier
\section{Ablation on Reflection Paradigm: Two-Stage and Multi-Round Programs}\label{app:shapes}

\begin{table}[H]
\caption{\textbf{Other program shapes} (H200, 128k context). Cost in \$/1M tokens; \vllmfull and \sys: P/D on 2P2D ($\delta=1$).}
\label{tab:shapes}
\centering\scriptsize
\setlength{\tabcolsep}{3pt}
\newcommand{\hd}[1]{\begin{tabular}[b]{@{}c@{}}#1\end{tabular}}
\begin{tabular}{@{}llrrrrr@{}}
\toprule
 & & \multicolumn{5}{c}{Cost (\$/1M)\,\lo}\\
\cmidrule(l){3-7}
Shape & Model & \vllm & \hd{\vllmfull\\w/o P/D} & \hd{\ours\\\textbf{w/o P/D}} & \vllmfull & \ours\\
\midrule
Two-stage & \glm & 0.435 & 0.494 & \best{0.309} & 0.595 & \scnd{0.358}\\
 & \qdense & 0.464 & 0.349 & \best{0.204} & 0.615 & \scnd{0.221}\\
 & \qhybrid & 0.404 & 0.398 & \best{0.250} & 0.659 & \scnd{0.313}\\
\midrule
Two-stage, & \glm & 0.463 & 0.476 & \best{0.276} & 0.549 & \scnd{0.317}\\
3 rounds & \qdense & 0.494 & 0.296 & \best{0.116} & 0.661 & \scnd{0.131}\\
 & \qhybrid & 0.424 & 0.366 & \best{0.152} & 0.685 & \scnd{0.209}\\
\midrule
Three-stage, & \glm & 0.375 & 0.369 & \best{0.156} & 0.518 & \scnd{0.176}\\
3 rounds & \qdense & 0.418 & 0.279 & \best{0.0690} & 0.616 & \scnd{0.0786}\\
 & \qhybrid & 0.358 & 0.296 & \best{0.0887} & 0.655 & \scnd{0.115}\\
\bottomrule
\end{tabular}
\end{table}

\begin{table}[H]
\caption{\textbf{\sys keeps the lowest program latency on other shapes} (the runs of Table~\ref{tab:shapes}). Mean program end-to-end latency (E2E) and decode latency (DL).}
\label{tab:shapes-lat}
\centering\scriptsize
\setlength{\tabcolsep}{2.5pt}
\newcommand{\hd}[1]{\begin{tabular}[b]{@{}c@{}}#1\end{tabular}}
\begin{tabular}{@{}llrrrrrrrrrr@{}}
\toprule
 & & \multicolumn{5}{c}{E2E (s)\,\lo} & \multicolumn{5}{c}{DL (ms/token)\,\lo}\\
\cmidrule(lr){3-7}\cmidrule(l){8-12}
Shape & Model & \vllm & \hd{\vllmfull\\w/o P/D} & \hd{\ours\\\textbf{w/o P/D}} & \vllmfull & \ours & \vllm & \hd{\vllmfull\\w/o P/D} & \hd{\ours\\\textbf{w/o P/D}} & \vllmfull & \ours\\
\midrule
Two-stage & \glm & 1{,}239 & 1{,}493 & \scnd{884} & 1{,}556 & \best{842} & 172 & 387 & 220 & \best{116} & \scnd{138}\\
 & \qdense & 631 & 532 & \scnd{295} & 767 & \best{237} & 74.3 & 122 & 60.8 & \best{5.0} & \scnd{23.3}\\
 & \qhybrid & 711 & 746 & \scnd{426} & 1{,}023 & \best{395} & 98.7 & 129 & 70.2 & \best{13.0} & \scnd{26.6}\\
\midrule
Two-stage, & \glm & 2{,}894 & 2{,}888 & \scnd{1{,}496} & 3{,}311 & \best{1{,}464} & 166 & 341 & 175 & \best{96.6} & \scnd{122}\\
3 rounds & \qdense & 1{,}514 & 935 & \scnd{336} & 1{,}874 & \best{287} & 71.5 & 94.4 & 30.5 & \best{3.0} & \scnd{14.4}\\
 & \qhybrid & 1{,}643 & 1{,}455 & \best{516} & 2{,}431 & \scnd{537} & 97.5 & 114 & 39.0 & \best{8.9} & \scnd{21.7}\\
\midrule
Three-stage, & \glm & 4{,}277 & 4{,}070 & \scnd{1{,}451} & 5{,}709 & \best{1{,}402} & 233 & 392 & 169 & \best{24.3} & \scnd{116}\\
3 rounds & \qdense & 2{,}339 & 1{,}569 & \scnd{340} & 3{,}348 & \best{298} & 103 & 159 & 29.0 & \best{3.1} & \scnd{15.2}\\
 & \qhybrid & 2{,}518 & 2{,}044 & \scnd{516.3} & 4{,}400 & \best{516.0} & 147 & 163 & 38.4 & \best{7.7} & \scnd{19.7}\\
\bottomrule
\end{tabular}
\end{table}

Table~\ref{tab:shapes} runs the systems of Tables~\ref{tab:main} and~\ref{tab:nopd}, with P/D on one split, on three more shapes.
Two-stage programs are direct refinement: the feedback-and-refinement stage reads the initial response and writes the feedback stage's review followed by the complete refined response, so one call both critiques and copies; the generation stage emits $O$ tokens and the feedback-and-refinement stage $2O$ (768\,/\,1,536 on \glm and \qdense, 1,024\,/\,2,048 on \qhybrid).
They reuse the three-stage programs' $N$ and concurrency limits.
Three-stage programs with 3 rounds chain three feedback--refinement rounds after the generation stage; each later stage's matched prefix grows by the previous round's outputs, and each round's refinement stage copies the latest refined response.
Their peak differs from the single-round one, so they run with their own probe and concurrency limit.
Two-stage programs with 3 rounds chain three feedback-and-refinement stages after the generation stage, each reviewing and rewriting the latest refined response.
On three-stage programs with 3 rounds \vllmfullnopd reduces \vllm's cost by 1.50$\times$ on \qdense and 1.21$\times$ on \qhybrid, and \vllm's cost per token stays at its single-round level (0.375, 0.418 and 0.358\,\$/1M on \glm, \qdense and \qhybrid, against 0.373, 0.418 and 0.357).
On two-stage programs \vllmfullnopd lowers \vllm's cost by 1.33$\times$ on \qdense, matches it on \qhybrid and costs 13\% more on \glm, where verification over an FP8 KV cache takes the longest (Figure~\ref{fig:verifycost}); with three rounds the pattern holds (1.67$\times$ and 1.16$\times$ lower, 3\% higher).
\sysnopd lowers cost by 1.41--2.27$\times$ (two-stage), 1.68--4.26$\times$ (two-stage, 3 rounds) and 2.39--6.06$\times$ (three-stage, 3 rounds) relative to \vllm, and each added round adds 8--39\% of a single-round three-stage program's cost under \sysnopd against 68--69\% under \vllm. With disaggregation, \sys costs 0.36--0.60$\times$ \vllmfull's on two-stage programs and, with 3 rounds, 0.20--0.58$\times$ on two-stage and 0.13--0.34$\times$ on three-stage programs, where \vllmfull recomputes each later stage's history (7.2--15.1M tokens on two-stage and 43.7--89.0M on three-stage programs with 3 rounds).
Table~\ref{tab:shapes-lat} reports the same runs' mean program E2E and decode latency, and under disaggregation \sys reduces E2E by 1.5--7.8$\times$ and decode latency by 1.2--7.4$\times$ relative to \vllm.

\FloatBarrier
\section{Adaptive Draft Length Details}\label{app:vb}

\sys keeps SuffixDecoding's suffix tree, scoring and acceptance rule~\cite{leviathan2023fast} and turns off its global tree.
The makespans behind Table~\ref{tab:ablation} are, without drafting, with the best static cap, with native drafting and with adaptive draft length, 1,088.8, 885.9, 868.8 and 824.6\,s for \glm on H200; 961.4, 698.7, 708.6 and 675.8\,s for \glm on the RTX PRO 6000 with NVFP4 weights and a BF16 KV cache, 15 programs, mean of two runs; 274.9, 282.4, 306.4 and 270.2\,s for \kimi on 4$\times$B200, 15 programs; and 539.5, 432.2, 362.7 and 362.9\,s for \qdense on H200. Adaptive draft length keeps 62\% of \glm's proposed draft tokens on H200, 58\% on the RTX PRO 6000, 19\% of \kimi's and 96\% of \qdense's.

\para{Probe.}
The probe runs the system's own engine (model, attention backend, KV precision, CUDA-graph mode, concurrency limit, draft cap) without adaptive draft length, under a scheduler that pads or cuts each request's draft to the query-row count a phase verifies; requests sample with the run's parameters, so rejection sampling takes the run's path.
It measures $B\in\{1,4,8,16,\text{concurrency limit}\}$ up to the limit and $n\in\{1,\dots,9,11,13,17,21,25,33\}$ up to $k{+}1$, plus ragged mixes for $B>1$, among them drafting requests beside one-row requests, from which the switching overhead $s_B$ is read, each at two contexts: $c_{\mathrm{hi}}$, the largest that 90\% of the pool admits for $B$ requests after their fixed state blocks and generation budget (capped at the model length), and $c_{\mathrm{lo}}=c_{\mathrm{hi}}/4$.
Requests never share KV pages; a point is the median of 10 steps after 2 warm-up steps and is kept only if 80\% of its steps ran the forced shape.
With $T_B(n,c)$ the median step time,
\begin{gather}
A_B(n)=\frac{T_B(n,c_{\mathrm{hi}})-T_B(n,c_{\mathrm{lo}})}{B\,(c_{\mathrm{hi}}-c_{\mathrm{lo}})},\label{eq:app-probe}\\
L_B\big(B(n{-}1)\big)=T_B(n,c_{\mathrm{lo}})-B\,c_{\mathrm{lo}}\,A_B(n),\nonumber
\end{gather}
both non-decreasing in $n$ except at $n=k{+}1$, which replays its own full CUDA graph and predicts only steps whose requests all sit there; lookups take the next measured $B$ and $n$ above, and the last slope beyond.
The ragged steps, predicted with the finished tables, seed $\rho$ with their median measured-to-predicted ratio.
A table is written only if every phase ran, every point is exact and $A_B(1)>0$ at every $B$; a run refuses a table from another model, KV precision, draft cap, CUDA-graph mode, concurrency limit or verification setting, identified by its SHA-256.
Backend and GPU are not checked, so each deployment runs its own probe.

\para{Free draft tokens and mixed steps.}
Without a per-request test of their odds, request $i$ keeps its first
\begin{equation}\label{eq:app-free}
\begin{split}
f_i=\max\big\{f\le d_i:\ &\rho\,c_i\big[A_B(j{+}1)-A_B(j)\big]\\
&\le\epsilon\,\hat T(S_{\mathbf 0})/B\ \ \forall j\le f\big\}
\end{split}
\end{equation}
draft tokens; like all kept draft tokens they remain subject to the step check of Eq.~(\ref{eq:stepcheck}), which drops every draft of the step when $\Gamma\le0$.
A step whose prefill tokens reach $N_{\mathrm{cb}}(B)$, the first probed point after which $L_B$ grows at least half as fast as the tokens it carries, or 1,024 tokens where the probe shows no such point, is compute-bound, and its drafts are verified as proposed; shorter chunks, such as the remainder of a prompt cut by the token budget, are predicted as requests of their own length and context.

\para{Why an accepted draft token is worth $\tau_i$.}
Speculative decoding does not change what a program emits: every stage emits its tokens whether they come from accepted draft tokens or from decode steps.
An accepted draft token therefore removes one decode token of its own request, whose predicted time is its share of a decode step's context-independent time plus its own one-row attention, $\tau_i=L_B(0)/B+c_iA_B(1)$, corrected by the decode class's measured-to-predicted ratio; prefill chunks change neither side, since drafting changes nothing in them.
The step objective, the expected decode seconds saved minus the verification seconds added,
\begin{gather*}
\Gamma(\mathbf k)=\textstyle\sum_i g_i(k_i)-\gamma\rho\,[\Delta L_B+s_B\sum_{j:k_j=0}c_j],\\
g_i(k)=\tau_i\textstyle\sum_{j\le k}a_i(j)-\rho\,c_i[A_B(1{+}k)-A_B(1)],
\end{gather*}
is separable over requests except for the step-shared terms, the added context-independent time $\Delta L_B$ and the switching overhead, which the step check of Eq.~(\ref{eq:stepcheck}) weighs once.
Eq.~(\ref{eq:cut}) maximizes $g_i$ over draft lengths at or beyond the free draft tokens, and the step check compares that per-request optimum with verifying nothing; the policy does not search the joint optimum, and a request with no draft that would otherwise pay the switching overhead is credited what its drafts save it.
A per-step ratio of tokens to seconds, which goodput controllers maximize~\cite{liu2024turbospec}, would couple all requests through its denominator; the engine's output rate is only logged.

\para{Invariance to a uniform slowdown.}
Let every measured step deviate from its predicted time by a factor $\sigma$ (a slower card, a shared GPU).
The decode ratio that corrects $\tau_i$ and the verification ratio that corrects the verification time both settle at $\sigma$, so every comparison in Eqs.~(\ref{eq:cut}) and~(\ref{eq:stepcheck}) is the one made at $\sigma=1$.
An additive per-step overhead the probe did not see enters the two ratios unequally, as their classes' mean steps differ; the guard $\gamma$ bounds how long such a misprediction loses.
The test for free draft tokens of Eq.~(\ref{eq:app-free}) is not invariant: it scales its left side by $\rho$ but not its right, so a slowdown shrinks the free region, and draft tokens that leave it are judged by the invariant Eq.~(\ref{eq:cut}).

\begin{figure}[H]
\centering
\includegraphics[width=0.9\linewidth]{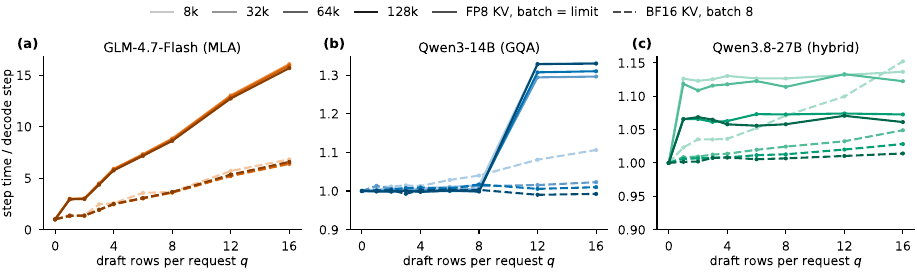}
\caption{\textbf{Verification time on H200, measured in a dense sweep.} Attention time of a step that verifies $q$ draft tokens per request, relative to a one-row decode step.}
\label{fig:verifysweep}
\end{figure}

\para{Dense sweep.}
A denser, attention-only sweep (Figure~\ref{fig:verifysweep}) separates three shapes with an FP8 KV cache.
It covers contexts of 8k--128k, with an FP8 KV cache at the FP8 engine's concurrency limit and a BF16 KV cache at batch 8, since BF16's pool holds fewer requests at long contexts.
On \glm, at the sweep's largest batch the time grows linearly from the first draft token ($q=1$: 2.9--3.0$\times$; $q=16$: 15.7--16.1$\times$), so a draft breaks even only at an acceptance of at least 0.92, and in a mixed batch one drafting request moves every request onto the grouped verify path (1.5--1.9$\times$), the switching overhead.
On \qdense the time is flat to $q=8$ (1.00$\times$) and 1.29--1.35$\times$ from $q=12$, and the knee follows the batch's longest query: one request past it slows the whole step, which per-request prediction misses.
On \qhybrid it stays at 1.06--1.14$\times$ for $q$ from 1 to 16; the one step is the switch from decode to verification.
With a BF16 KV cache, \glm also grows linearly from the first draft, at about half the slope: at 128k and the sweep's largest batch, $q=1$ takes 1.39$\times$ against 2.94$\times$ with FP8 and $q=16$ 7.15$\times$ against 15.68$\times$.
The decode kernel runs equally fast with either KV precision, while grouped verification is 2.1--2.3$\times$ faster with BF16, so FP8's extra time lies in the verify kernel; a mixed batch with one drafting request runs at 0.82$\times$ with BF16 and 1.62$\times$ with FP8, so BF16 pays no switching overhead.
With an FP8 KV cache, adaptive draft length on \glm therefore drafts less.
\qdense with BF16 stays within 0.99--1.11$\times$ to $q=16$, while FP8 shows its knee (1.29--1.35$\times$ from $q=12$) at every context and batch; \qhybrid with BF16 stays at 1.00--1.15$\times$, with neither knee nor switch.
Figure~\ref{fig:verifycost}a plots per-token attention times that the probe derives from measured step times at each engine's concurrency limit, whereas this sweep times the attention kernel directly, so their ratios differ.

\FloatBarrier
\section{Locality-Aware P/D Details}\label{app:pd}

\begin{figure}[H]
\centering
\includegraphics[width=\linewidth]{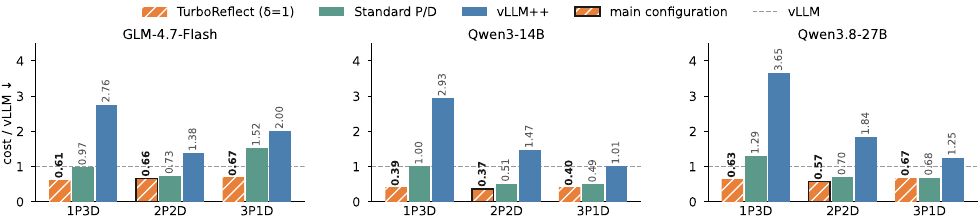}
\caption{\textbf{Cost of every split into prefill and decode instances} (128k, 4$\times$H200), relative to \vllm, with \sys at $\delta=1$.}
\label{fig:pd-splits}
\end{figure}

Disaggregation lowers the tail more than the mean, as prefill no longer lands in the steps a decoding request waits on: the p99 decode latency over 10\,s windows falls from 3,079\,ms/token without P/D to 146\,ms/token with it on \qdense and from 2,629 to 454\,ms/token on \glm.

\para{Full statement of Proposition~\ref{prop:budget}.}
On a decoding engine, let step $s^\circ$ grant chunks of total predicted extra time $\hat x^\circ$ while $b^\circ$ requests decode, and let $\mathcal W_t$ be the steps that ended in the $W$ seconds before $s^\circ$ is scheduled.
Then $\sum_{s\in\mathcal W_t} b_s x_s + b^\circ\hat x^\circ \le \delta\sum_{s\in\mathcal W_t} b_s p_s + b^\circ\cstep$, with $\cstep=\eta\delta W$,
except for steps in which the liveness rule runs one block and for exempt requests (a prompt's last tokens).
Hence the token-weighted mean decode slowdown in such a window, $\sum_s b_s(p_s+x_s)/\sum_s b_s p_s$, is at most $1+\delta+b^\circ\cstep/\sum_s b_s p_s$.
A window ending between grants satisfies the same bound while the decode work that left it since the last grant is at most the decode work that entered it.

\begin{figure}[H]
\centering
\includegraphics[width=\linewidth]{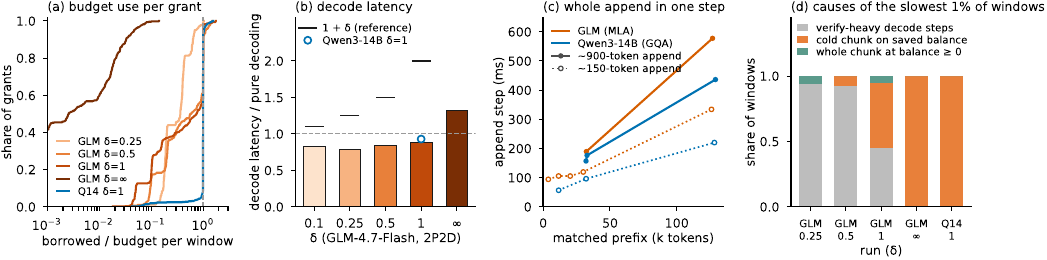}
\caption{\textbf{Budget accounting on decode instances, measured in the formal runs} (H200, three-stage, 128k, 2P2D).}
\label{fig:pdbudget}
\end{figure}

For a steady batch of $b$ requests $\sum_s b_sp_s$ is at most about $bW$, so the last term is at least $\cstep/W=\eta\delta$ and the guarantee is never tighter than a mean slowdown of $1+\delta(1+\eta)$ (2.5 at $\delta=1$, $\eta=0.5$); the measured budget use (Figure~\ref{fig:pdbudget}) shows how close runs come to $1+\delta$.

\para{Predicted times.}
One fit per deployment and context predicts the time of a chunk of $\ell$ new tokens over $H$ cached ones as
\begin{equation}\label{eq:app-kappa}
\kappa(H,\ell)=\kappa_0+\kappa_1\ell+\kappa_2\,\ell\big(H+\tfrac{\ell}{2}\big)+\kappa_3\ell^2+\kappa_4H,
\end{equation}
where $\kappa_4H$ is latent attention's re-expansion of the $H$ cached latents, paid by a chunk of any length ($\kappa_4\approx0$ on grouped-query attention).
The coefficients come from non-negative least squares on relative error over the step trace of one \sys run built like the P/D engines (80\% fitted, 20\% held out); a run refuses a fit from another engine configuration (model, dtypes, KV precision, chunk, attention and MoE backends, CUDA-graph mode, tensor parallelism).
A prefill in its own steps is predicted to take $\rho_{\mathrm{pre}}\sum_k\kappa(H_k,\ell_k)$ over its chunks, chunks riding in decode steps $\rho_{\mathrm{mix}}\sum_k(\kappa(H_k,\ell_k)-\kappa_0)$, and decode steps are predicted from their requests, query tokens per request (draft tokens included) and context read, times $\rho_{\mathrm{dec}}$; each $\rho$ is the engine's running measured-to-predicted ratio for that step class, used after ten steps and pushed about once a second.
Transfers follow a linear latency--bandwidth model, $\Tkv(m)=\alpha_{\mathrm{kv}}+m\,\beta_{\mathrm{kv}}$, fitted on the connector's bring-up transfers; on hybrid models bytes per token count attention layers only.

\para{Completion estimate.}
For option $o$ on engine $e$, let $N$ be the stage's prompt length, $m_e$ the block-aligned hit predicted on $e$ (zero on a prefill instance that has received more tokens than its pool holds since the program last ran there), $H_h$ the block-cut matched prefix the home's hold offers, $n^{\mathrm{pull}}=\mathbf 1[e\neq h]\max(0,\min(H_h,N)-m_e)$, $H=m_e+n^{\mathrm{pull}}$, and $n^{\mathrm{back}}=N-m_h$, what the home reads back after a prefill elsewhere.
$C_o$ is the predicted time of $N-H$ tokens over $H$, riding in decode steps if $e$ decodes and in their own steps otherwise.
In-flight transfers on the links of $e$ and $h$, ordered by start $t_k$ and moving $m_k$ tokens, free the link at
\begin{gather}
\lambda_k=\max(\lambda_{k-1},t_k)+\Tkv(m_k),\quad \lambda_0=-\infty,\label{eq:app-link}\\
\Lambda=\max(0,\lambda_K-t_{\mathrm{now}}),\nonumber
\end{gather}
so a new transfer is predicted to queue behind those already placed, not as if alone.
Then
\begin{equation}\label{eq:app-finish}
\begin{aligned}
\hat t^{(0)}_o&=Q_e+\tau_o,\\
\hat t^{(1)}_o&=\max(\hat t^{(0)}_o,\Lambda)+\Tkv(n^{\mathrm{pull}}),\\
\hat t^{(2)}_o&=\hat t^{(1)}_o+C_o,\\
\hat t_o&=\max(\hat t^{(2)}_o,\Lambda)+\Tkv(n^{\mathrm{back}}),
\end{aligned}
\end{equation}
where the second line applies only if a pull moves tokens and the last only when the home reads back a prefill done elsewhere (otherwise each passes the previous value through), $Q_e$ is the prefill placed on $e$ ahead of the stage (all of it for a first stage, other later stages' for a later stage, since decode-first engines run appends before first-stage chunks), and $\tau_o$ is the budget wait below.
$\hat t_o$ closes a later stage's off-home options that would finish after its home (the leave-home rule), chooses in the tail, breaks ties of Eq.~(\ref{eq:phi}), and closes a pull that cannot start 5\,s before the hold ends.

\para{Loads and the projected makespan.}
An engine's load $T_e$ is its committed, unfinished prefill, plus the drain time of the requests homed on it (each segment predicted at the shrinking batch and its mid-way context), plus, on a decode instance, its share of the decode of first stages not yet placed, at the steady batch its free pool admits.
The untaken prefill $U$ is the smallest predicted time of each queued stage plus each announced first stage at the mean first-stage prompt.
$\Delta_o$ adds the option's owed prefill divided by $\theta_e$ on the engine that runs it; a first stage also trades its share of steady decode for its marginal drain on its home, and a move shifts the program's drain to the target.
The left side of $\sum_e\theta_e\max(0,\Psi-T_e-\Delta_e)=U$ is continuous, non-decreasing in $\Psi$ and strictly increasing above $\min_{e:\theta_e>0}(T_e+\Delta_e)$, so for $U>0$ the water level $\Psi$ is unique; with every $\theta_e=1$ and $\Psi\ge\max_e(T_e+\Delta_e)$ it is the mean $(\sum_e(T_e+\Delta_e)+U)/|\Pset\cup\Dset|$.
A decoding engine under budget takes prefill at $\theta_e=\delta/(1+\delta)$ because, by Proposition~\ref{prop:budget}, its extra time is at most $\delta$ times its decode time up to one step cap, i.e., about $\delta/(1+\delta)$ of its time.
Ties within 1\,ms go to the smaller $\hat t_o$, so when the water level dominates a stage goes where it finishes first.
The tail starts when at most two programs per engine remain or a remaining critical path exceeds $\Phi$; stages then go by remaining critical path, each where it finishes first.
A later stage closed everywhere, and on its home only by the budget, runs on its home, paced, never on a prefill instance that would recompute it.

\para{Smallest efficient chunk.}
A chunk pays its fixed overhead once, so a cold chunk must reach
\begin{equation}\label{eq:app-lmin}
\begin{split}
\lmin(H)=\min\big\{\ell:\ &\kappa_4H+\kappa_0\mathbf 1_{\mathrm{own}}\\
&\le\epsseg\,\big(\kappa(H,\ell)-\kappa_0-\kappa_4H\big)\big\},
\end{split}
\end{equation}
over positive multiples $\ell$ of the block size, where $\mathbf 1_{\mathrm{own}}=1$ for a chunk in its own step and 0 for one riding a decode step.
On latent attention $\lmin$ grows with $H$; on grouped-query attention it is about one block.

\para{Budget wait.}
From an engine's pushed balance $\Omega_e$ and decoding requests $b_e$ ($b_e=1$ under time weighting), an option on a decoding engine with $0<\delta<\infty$ waits
\begin{equation}\label{eq:app-wait}
\tau_o=\frac{1+\delta}{\delta\,b_e}\,\max\big(0,\ \mathbf 1_{\mathrm{cold}}(o)\,b_e\,C_o-\Omega_e\big),
\end{equation}
since the engine repays $\delta$ seconds of extra per second of decode work, i.e., an owed second in $(1+\delta)/\delta$ seconds of wall time at the share $\theta_e$.
$\mathbf 1_{\mathrm{cold}}(o)=1$ for a first stage or any stage on a prefill instance, which waits until the balance covers its predicted time, and 0 for a later stage on a decode instance, which starts once the balance is non-negative and so waits only for what is already owed.
$\tau_o=0$ on an engine that decodes nothing, has no budget or has $\delta=\infty$; at $\delta=0$ it is infinite once anything is owed.

\begin{algorithm}[t]
\caption{Relative decode-latency budget on a decoding engine, one scheduler step (engine side of \S\ref{sec:design-pd}).}
\label{alg:budget}
\begin{algorithmic}[1]
\REQUIRE $\delta$, window $W$, step share $\eta$; fitted $\kappa$ and online $\rho_{\mathrm{mix}}$; balance $\Omega$, Eq.~(\ref{eq:balance})
\STATE $b\gets$ requests decoding this step ($1$ under time weighting); $r\gets\eta\delta W$ \COMMENT{the step cap $\cstep$}
\IF{$b=0$}
  \STATE schedule prefill natively; {\bfseries stop} \COMMENT{inactive}
\ENDIF
\STATE schedule every decode and verification request first
\FOR{each prefill request $q$ over $H_q$ cached tokens, appends before first stages}
  \IF{$q$ computes only its prompt's last tokens}
    \STATE $r\gets r-\hat x(q)$ \COMMENT{exempt: owes nothing}
  \ELSIF{$\Omega<0$}
    \STATE hold $q$ this step \COMMENT{debt}
  \ELSE
    \STATE $g\gets$ largest block-aligned chunk of $q$ with $\hat x(g)\le r$, $\hat x(g)=\rho_{\mathrm{mix}}(\kappa(H_q,g)-\kappa_0)$
    \IF{$g=0$ \AND no chunk ran this step \AND one block takes longer than $\eta\delta W$}
      \STATE $g\gets$ one block \COMMENT{liveness}
    \ELSIF{$q$ is a first stage that this decode instance prefills}
      \STATE $g\gets$ Eq.~(\ref{eq:app-cold}) \COMMENT{no overdraft; at least $\lmin(H_q)$}
    \ENDIF
    \IF{$g>0$}
      \STATE grant $g$; $r\gets r-\hat x(g)$; $\Omega\gets\Omega-b\,\hat x(g)$
    \ELSE
      \STATE hold $q$ this step
    \ENDIF
  \ENDIF
\ENDFOR
\STATE after the step: book $b\,p_s$ and $b\,x_s$ \COMMENT{$p_s$ includes verification at its predicted time}
\end{algorithmic}
\end{algorithm}

\para{The engine-side budget.}
Algorithm~\ref{alg:budget} shows one step on a decoding engine.
A first-stage chunk that a decode instance prefills is
\begin{equation}\label{eq:app-cold}
g=\begin{cases}0 & \text{if } b\,\hat x(\ell'_{\min})>\Omega_t,\\[2pt] \max(\ell'_{\min},\ell^{\Omega}) & \text{otherwise,}\end{cases}
\end{equation}
with $\ell^{\Omega}=\max\{\ell\le\ell_{\mathrm{cap}}:\ b\,\hat x(\ell)\le\Omega_t\}$, $\ell_{\mathrm{cap}}$ the largest block-aligned chunk the step's remaining cap allows, and $\ell'_{\min}=\min(\ell_{\mathrm{cap}},\lmin(H))$; either way $b\,\hat x(g)\le\Omega_t$.

\para{Proof of Proposition~\ref{prop:budget}.}
We use the engine's own accounting: an ended step carries its predicted $p_s$ and measured extra $x_s$, and a chunk granted in the step being scheduled carries its predicted extra time $\hat x$, weighted by the requests $b^\circ$ decoding in that step, in $\mathrm{pending}_t$.
Fix a step $s^\circ$ in which a chunk is granted, let $t$ be the start of its scheduling and $\mathcal W_t$ the steps that ended in $(t-W,t]$.
At $t$, $\mathrm{pending}_t=0$, so $\Omega_t=\delta P_t-X_t$ with $P_t=\sum_{s\in\mathcal W_t}b_sp_s$ and $X_t=\sum_{s\in\mathcal W_t}b_sx_s$.
Let $\hat x_1,\dots,\hat x_m$ be the predicted extra times of the chunks granted in $s^\circ$, in grant order (appends first), and $\hat x^\circ=\sum_j\hat x_j\le\cstep$ by the step cap.
Before the $j$-th grant the balance is $\Omega_t-b^\circ\sum_{i<j}\hat x_i$; an append is granted only if it is non-negative, a first-stage chunk only if it is at least $b^\circ\hat x_j$, by Eq.~(\ref{eq:app-cold}).
If the last grant is a first-stage chunk, the balance after it is non-negative; if it is an append, at least $-b^\circ\hat x_m\ge-b^\circ\cstep$.
In both cases
\begin{equation}\label{eq:app-window}
X_t+b^\circ\hat x^\circ\le\delta P_t+b^\circ\cstep,
\end{equation}
the proposition's inequality, with the cap counted once per request decoding in $s^\circ$, for the window ending at $s^\circ$'s start with $s^\circ$ counted at its predicted time, and dividing by $P_t+b^\circ p_{s^\circ}\ge P_t$ bounds the mean slowdown by $1+\delta+b^\circ\cstep/(P_t+b^\circ p_{s^\circ})$.
A debt left by an append blocks every later grant until $\Omega\ge0$ again, so overdrafts do not accumulate: each grant satisfies Eq.~(\ref{eq:app-window}) afresh.
A liveness block runs when the balance is non-negative but one block exceeds the whole cap, and exempt requests take cap room but owe nothing; these are the exceptions the proposition names.
Verification is booked as decode work: a step with only generating requests books all its time in $p_s$, and in a mixed step the generating requests, verification included, are booked at the corrected predicted time of \S\ref{sec:design-spec}, so only that predicted time's error reaches $x_s$.
When $s^\circ$ ends its measured extra replaces $\hat x^\circ$, so a prediction error enters the balance once and delays later grants by exactly that error, which $\rho_{\mathrm{mix}}$ shrinks online.\hfill$\square$

\para{Scope of the bound.}
Under time weighting ($b_s\equiv1$) the last term of Eq.~(\ref{eq:app-window}) is $\cstep$; under token weighting both sides are request-seconds, and the cap counts once per request decoding in the overdrawing step, i.e., $\cstep$ per decoding request.
Eq.~(\ref{eq:app-window}) holds for every window the engine evaluates, which ends when a chunk is granted.
A window ending between grants gains no extra beyond exempt requests and liveness blocks but loses decode work at its left edge, so it satisfies the bound whenever the decode work that left it since the last grant is at most the decode work that entered it, as on an engine that keeps decoding at a steady batch.
Single steps are not bounded: on latent attention a step carrying a first-stage chunk that the decode instance prefills pays one re-expansion of the cached context.
Figure~\ref{fig:pdbudget} reports the measured accounting.

\para{Idle instances.}
Standard placement leaves one side of the split without work (idle GPU-seconds summed over a role's instances, $(1-\text{busy share})\times$ makespan): at 1P3D, \vllmfull's decode instances idle for 11.3k, 8.5k and 9.6k GPU-seconds on \glm, \qdense and \qhybrid and \nativepd's for 2.0k, 2.5k and 2.0k; at 3P1D the prefill side idles instead (\vllmfull 6.5k and \nativepd 5.6k GPU-seconds on \glm).

\para{Budget use.}
We keep $\eta=0.5$, report the token-weighted mean and analyze the windows that exceed $1+\delta$.
At the main-table points (2P2D, $\delta=1$) the token-weighted mean decode latency is 141\,ms/token on \glm and 23.7\,ms/token on \qdense.
Figure~\ref{fig:pdbudget} replays the accounting from the step traces of the main-table and $\delta$-sweep runs, on \glm at $\delta\in\{0.25,0.5,1,\infty\}$ with $\infty$ run as 1000, and on \qdense at $\delta=1$.
Panel (a) divides each 10\,s window's borrowed time $\sum_sb_sx_s+b^\circ\hat x^\circ$ by its budget $\delta\sum_sb_sp_s$ at every grant.
Per run, 92--100\% of grants end windows within the budget itself, and every grant past the budget is a feedback- or refinement-stage append.
Panel (b) divides the token-weighted mean decode latency by the pure-decode step time, adds $\delta=0.1$, and marks $1+\delta$ as a reference, not the bound.
Mean decode latency is 0.79--0.88$\times$ the pure-decode step time at $\delta\le1$ and 1.32$\times$ at $\delta=\infty$.
Panel (c) gives binned medians of the time of a step that runs a later stage's whole append on its matched prefix, and an append on a 126k prefix takes 578\,ms on \glm's latent attention against 436\,ms on \qdense.
Panel (d) attributes the slowest 1\% of decode windows.
At $\delta\le0.5$ more than 90\% of them are verify-heavy decode steps (58--80 draft tokens per step) with no chunk, and at $\delta=1$ half, and at $\delta=\infty$ all, come from a first-stage chunk that spends the balance saved over pure-decode windows.

\FloatBarrier
\section{Adaptive Draft Length: Accuracy of Predicted Step Times and Acceptance Model}\label{app:calib}

\begin{table}[H]
\caption{\textbf{How well the probe's table predicts the time of steps it did not measure.} Probe: GPU-minutes to build the table. Ragged: probe steps in which requests verify different numbers of draft tokens, which the table predicts by extrapolating from uniform shapes; median absolute error of the table's predicted time. Real: steps of the formal runs; median absolute error of the predicted times \sys uses, after online correction.}
\label{tab:costmodel}
\centering\scriptsize
\setlength{\tabcolsep}{3.5pt}
\begin{tabular}{@{}llrcc@{}}
\toprule
Deployment & Verification kernel, draft cap & Probe\,\lo & Ragged\,\lo & Real\,\lo\\
\midrule
H200 \glm & Triton MLA g32, $k=16$ & 21.1\,min & 2.4\% & 0.2\%\\
H200 \qdense & FA3, $k=16$ & 4.9\,min & 0.68\% & 1.6\%\\
H200 \qhybrid & FA3 + GDN, $k=8$ & 6.3\,min & 0.39\% & 1.1\%\\
H200 \qhybrid, video & FA3 + GDN, $k=8$ & 8.4\,min & 0.57\% & 1.0\%\\
\bottomrule
\end{tabular}
\end{table}

\sys predicts the time of every decode and verification step with a step-time table that a short probe measures once on the deployment (Eq.~(\ref{eq:stepcost}) and Appendix~\ref{app:vb}), and adaptive draft length chooses each request's draft length $k_i$ by these predicted times (\S\ref{sec:design-spec}, Algorithm~\ref{alg:vb}); Table~\ref{tab:ablation} shows the resulting cost.
This appendix checks how accurately these predicted times match measured step times, and how well the acceptance model is calibrated.

\para{Step-time table.}
Table~\ref{tab:costmodel} gives one row per deployment.
Probe is the GPU time spent building the table.
Ragged covers the probe's ragged steps, in which requests verify different numbers of draft tokens, which the table predicts by extrapolating from uniform shapes, and reports the table's median absolute prediction error.
Real covers the steps of the formal runs and reports the median absolute error of the predicted times \sys uses, with the per-class measured-to-predicted correction of \S\ref{sec:design-spec}.
The table extrapolates within 2.4\% and the corrected predicted times stay within 1.6\% on real steps, so the predicted times that set each draft length track the measured time.

\para{Acceptance model.}
We measure how well the predicted acceptance probabilities $a_i(j)$ match observed acceptance by the expected calibration error $\mathrm{ECE}=\frac1N\sum_{q=1}^{10}\big|\sum_{\mathcal Q_q}a_i(j)-\sum_{\mathcal Q_q}\mathbf 1[\text{first }j\text{ accepted}]\big|$ over the $N$ verified positions $(i,j)$, in 10 equal-width bins $\mathcal Q_q$ of predicted probability.
On the H200 deployments it is 1.0--4.5\% (Table~\ref{tab:mech}), so $a_i(j)$ tracks observed acceptance.

\FloatBarrier
\section{Benchmark Details}\label{sec:bench}\label{app:bench}\label{app:bench-text}\label{app:bench-video}\label{app:bench-workload}

We evaluate \sys on LongBench-Internal, an auxiliary benchmark based on LongBench-v2~\cite{bai2025longbench}, with a text part that casts LongBench-v2's documents and questions into a fixed reflection structure with goal criteria and a multimodal part of synthesized video-editing tasks.
The public RULER~\cite{hsieh2024ruler} and LongBench-v2 are additionally run with their own prompts for the performance evaluation in Appendix~\ref{app:quality}.
Both parts share a unified task schema, stage prompt templates, and program shapes.

\subsection{Reflection Structure and Prompt Templates}

\para{Task schema and program shapes.}
Each task is defined by a system role, a task brief, context material, and goal criteria written as \emph{requirement --- judge: condition} with the overall goal first (Table~\ref{tab:schema}).
A shared renderer turns each task into a reflection program under three shapes:
(1)~\emph{three-stage}, consisting of a generation stage, a feedback stage, and a refinement stage,
(2)~\emph{two-stage}, consisting of a generation stage and a merged feedback-and-refinement stage that writes the review and the complete refined response in one call, and
(3)~\emph{multi-round}, consisting of a generation stage followed by repeated feedback--refinement rounds or repeated merged stages.
One model executes all stages with no external judge or environment feedback, and stop rules never read generated text so that every stage in the program's shape runs.

\begin{table}[H]
\caption{\textbf{Task schema.} $^*$Optional field.}
\label{tab:schema}
\centering\scriptsize
\setlength{\tabcolsep}{4pt}
\begin{tabular}{@{}l>{\raggedright\arraybackslash}p{2.6cm}>{\raggedright\arraybackslash}p{3.1cm}>{\raggedright\arraybackslash}p{3.1cm}@{}}
\toprule
Field & Content & LongBench-Internal (text) & LongBench-Internal (video)\\
\midrule
\texttt{id}, \texttt{title} & identifier, name & LongBench-v2 item ID & task identifier\\
\texttt{system} & role, one per dataset & analyst & video editor\\
\texttt{user\_task} & brief and deliverable & brief, deliverable & brief, plan format\\
\texttt{context} & named sections, rendered in order & \texttt{material}, \texttt{question} & \texttt{clips}, text sections$^*$\\
\texttt{rubric} & goal criteria & 3 common, 1 per domain & 2--7 per task\\
\texttt{output\_spec} & deliverable for checks, never rendered & 300--600 words, answer line & plan line formats\\
\texttt{videos}$^*$ & clip files, in order & -- & 1--25 clips\\
\bottomrule
\end{tabular}
\end{table}

\para{Prompt templates (verbatim).}
The generation stage's prompt consists of the system role and one user message rendered as follows (\texttt{<...>} is filled from the task, with each context section opening with its first line as a \texttt{\#\#} heading):

\smallskip
{\scriptsize\ttfamily\raggedright\noindent
\# Task\\
<user\_task>\\[2pt]
\# Context\\
<one placeholder per clip, video only>\\
\#\# <first line of each context section>\\
<rest of the section>\\[2pt]
\# Rubric (the script must satisfy all of these)\\
1. <criterion 1>\\
2. <criterion 2> \dots\\[2pt]
<generation instruction>\par}
\smallskip

\noindent The stage instructions are identical on both parts:

\smallskip
{\footnotesize\noindent\textbf{Generation stage} (after the task, same message). Complete the task above. Follow all requirements in the original request and return the response in the requested format.\par
\smallskip
\noindent\textbf{Feedback stage.} Review your latest response against the goal criteria in the original task. Judge what the response actually contains, not what it says it does, and check it against the source material.\\
First judge, then act:\\
1.~JUDGE the latest response:\\
\hspace*{1em}- accomplished: every goal criterion is met;\\
\hspace*{1em}- in\_progress: some criteria are not met yet, but revising this response can meet them;\\
\hspace*{1em}- failed: it is wrong, broken, or contradicted by the source material.\\
2.~ACT: if every goal criterion is met, finish. Otherwise ask for the next one or two most important changes, the way a demanding but fair client would: short, specific, and never beyond the goal criteria. Do not produce the revised response in this stage.\\
Format your review as:\\
\texttt{OUTCOME: accomplished | in\_progress | failed}\\
\texttt{REASON: <one short sentence grounded in the response and the source material>}\\
\texttt{NEXT: DONE, or the requested change(s)}\par
\smallskip
\noindent\textbf{Refinement stage.} Revise your latest response to make the change(s) requested in the review above.\\
Keep everything that already meets the goal criteria. If the review says DONE, return the response unchanged.\\
Return the complete revised response in exactly the format requested by the original task. Do not include the review, revision notes, or any discussion of the edits.\par
\smallskip
\noindent\textbf{Feedback-and-refinement stage (two-stage).} Review your latest response against the goal criteria in the original task, then revise it in the same reply. If your previous reply ended with a revised response, that revised response is the latest response. Judge what the response actually contains, not what it says it does, and check it against the source material.\\
First judge, then act:\\
1.~JUDGE the latest response:\\
\hspace*{1em}- accomplished: every goal criterion is met;\\
\hspace*{1em}- in\_progress: some criteria are not met yet, but revising this response can meet them;\\
\hspace*{1em}- failed: it is wrong, broken, or contradicted by the source material.\\
2.~ACT: if every goal criterion is met, keep the response unchanged. Otherwise name the next one or two most important changes, the way a demanding but fair client would: short, specific, and never beyond the goal criteria. Then make them, keeping everything that already meets the goal criteria.\\
Format your reply as:\\
\texttt{OUTCOME: accomplished | in\_progress | failed}\\
\texttt{REASON: <one short sentence grounded in the response and the source material>}\\
\texttt{NEXT: DONE, or the change(s) made below}\\
\texttt{REVISED RESPONSE:}\\
\texttt{<the complete revised response, in exactly the format requested by the original task; unchanged if NEXT is DONE>}\\
In a multi-round two-stage program the same instruction follows each reply, and the refined response after the last \texttt{REVISED RESPONSE:} line is the round's output.\par}
\smallskip

\para{Later-stage prompts.}
On LongBench-Internal, each later stage is a single user message after the system role: the task without the generation instruction, each upstream output under a header (\texttt{Draft:} and \texttt{Critique:}, numbered by round when a program has multiple rounds), and the stage's instruction; all efficiency experiments use this format.
On RULER and LongBench-v2, whose prompts are single user messages, each later stage instead extends the previous stage's chat history: the feedback prompt appends the initial response as an assistant turn and the feedback instruction as a user turn, and the refinement prompt adds the feedback response and the refinement instruction.

\para{RULER and LongBench-v2.}
RULER's four tasks are generated with its own templates and scored with its \texttt{string\_match\_all}.
LongBench-v2 runs all 503 items with its official zero-shot prompt, middle-truncating each document so that the prompt fits 32k tokens, and reads answers with its own extraction.
On both, the benchmark's prompt is the generation stage's only message, and the feedback and refinement stages append the instructions above.
We will release the code of \sys with the build and scoring scripts that regenerate the RULER, LongBench-v2, and LongBench-Internal text programs from the public releases, and, for its video tasks, a task-format specification and a format checker.

\subsection{Preparation of LongBench-Internal (text)}

\para{Task formulation and criteria (verbatim).}
We cast the 503 items of LongBench-v2~\cite{bai2025longbench} across its six domains into evidence reports, keeping gold answer letters separate for scoring.
The system role is: \emph{You are a careful analyst. You answer questions about long material using only that material, and you show the evidence for every conclusion.}
The brief is: \emph{I need a reliable answer to the question that follows the material below, with the reasoning shown so I can check it. Use only the material. Pick one option, quote the passages that decide it, and explain why each of the other options is wrong. Finish with a line of the form ``The correct answer is (X)''.}
The deliverable is: \emph{Deliverable: a written answer of about 300 to 600 words containing the chosen option; the quoted evidence, with where each passage sits; one reason for each rejected option; and the final line ``The correct answer is (X)''.}
\texttt{context} holds \texttt{Material} (the document) followed by \texttt{Question} (the question and options (A)--(D)).
The goal criteria consist of three common criteria and one domain-specific criterion:

\smallskip
{\footnotesize
\begin{enumerate}
\item overall goal: answer the question from the material and show why --- judge: the response ends with one line ``The correct answer is (X)'' naming exactly one option, and that choice follows from evidence quoted from the material
\item ground the answer in the material --- judge: every quoted passage appears in the material and bears on the question; no step relies on outside knowledge
\item rule out the other options --- judge: each option not chosen is rejected with a specific reason taken from the material
\item one of: \emph{single-document QA}: locate the deciding evidence --- judge: each quoted passage says where in the document it sits (section, chapter or nearest heading); \emph{multi-document QA}: use every document the question depends on --- judge: each quote names the document it comes from, and every document the question compares is quoted at least once; \emph{long in-context learning}: apply what the material teaches --- judge: the answer cites the specific examples, rules or entries from the material that it follows; \emph{long dialogue}: track who said what --- judge: each quoted turn names its speaker and roughly where it falls in the conversation; \emph{code repository}: point to the code --- judge: the response names the files, functions or classes it relies on and quotes the relevant lines; \emph{structured data}: read the data exactly --- judge: the response cites the specific rows, fields or entities it uses and shows any computation
\end{enumerate}}

\para{Context truncation and redundant decoding.}
Following LongBench-v2, each document is middle-truncated, keeping head and tail, per tokenizer to a 32k- or 128k-token generation prompt, and shorter items are left out, yielding 388--393 items at 32k and 201--207 at 128k (Table~\ref{tab:bench}c).
Because the refinement stage returns the complete revised response, spans of at least eight tokens copied from the initial response cover a median of 97\% of a refinement's tokens on \glm, 98\% on \qdense, and 46\% on \qhybrid, against a median of 0--11\% for feedback stages, measured on H200 at 32k over 200 programs per model with natural end-of-sequence and a BF16 KV cache.

\subsection{Structure and Statistics of LongBench-Internal (video)}

\para{Task structure and deliverable format.}
LongBench-Internal (video) comprises 117 synthesized video-editing tasks, 76 storyline and 41 talking-head, spanning 799 video clips with 8.0 hours of footage in total, 1--25 clips and 2--7 goal criteria per task, and a text section in 43 tasks, as Table~\ref{tab:bench}a--b summarizes.
The system role is: \emph{You are a professional video editor. You plan edits from the raw clips you are given, using only what they show and sound like, and you state every cut, overlay and music choice precisely enough to be executed as written.}
Following the task brief, the generation and refinement stages output an edit plan in the following format:

\smallskip
{\scriptsize\ttfamily\raggedright\noindent
Deliver the edit plan as plain lines in exactly this format:\\
- \textasciigrave SEGMENT <n>: clip <k> <in>{\rmfamily\textendash}<out> s\textasciigrave, one line per segment in playback order, with in and out points in that clip's own seconds;\\
- \textasciigrave TEXT\textasciigrave, \textasciigrave CAPTION\textasciigrave, \textasciigrave MUSIC\textasciigrave\ and \textasciigrave TITLE\textasciigrave\ lines as \textasciigrave<KIND> <start>{\rmfamily\textendash}<end> s: <content>\textasciigrave, and \textasciigrave BROLL <start>{\rmfamily\textendash}<end> s: clip <k> <in>{\rmfamily\textendash}<out> s\textasciigrave, with start and end in seconds of the edited video;\\
- a final line \textasciigrave RUNTIME: <seconds>\textasciigrave.\par}
\smallskip

\noindent\texttt{context} holds \texttt{Clips}, one line per clip (\texttt{Clip <k> {\rmfamily\textemdash}\ <duration> s, <w>x<h>, audio yes/no}), preceded by each clip's vision placeholder, and optional text sections.
Every stage carries the same clips under the same identifiers as shared context.
Tasks are banded by estimated vision tokens, at 2 frames per second and at most 12,288 embeddings per clip under the \qhybrid processor, into short ($<$48k), medium (48--96k), and long (96--250k) bands, where video tokens make up at least about 90\% of every medium or long prompt.
The 4 tasks beyond 250k are not run (Table~\ref{tab:bench}b).

\begin{table}[H]
\caption{\textbf{Summary of LongBench-Internal.} (a)~Overview of both parts. (b)~LongBench-Internal (video) by vision-token band (\qhybrid processor): vision tokens min / median / max, clips per task median (max), and footage per task (median). (c)~LongBench-v2 items per domain across the three models' tokenizers.}
\label{tab:bench}
\centering\footnotesize
\begin{tabular}{@{}l>{\raggedright\arraybackslash}p{6.3cm}>{\raggedright\arraybackslash}p{6.3cm}@{}}
\toprule
\multicolumn{3}{@{}l}{\emph{(a) Overview}}\\
 & LongBench-Internal (text) & LongBench-Internal (video)\\
\midrule
Source & LongBench-v2~\cite{bai2025longbench}, recast as evidence reports & synthesized video-editing tasks\\
Tasks & 503 source items (311 hard, 192 easy) in six domains & 117 tasks (76 storyline, 41 talking-head)\\
Material & documents middle-cut to a 32k- or 128k-token generation prompt & 1--25 clips per task (median 6), 799 clips, 8.0\,h total; text in 43 tasks\\
Context & 32k or 128k tokens & 4.7k--240k vision tokens (evaluated bands) and 0.6k--4.2k text tokens\\
Goal criteria & 4 (three shared, one per domain) & 2--7 per task (median 4)\\
Output & evidence report ending ``The correct answer is (X)'' & edit plan: SEGMENT, TEXT, CAPTION, MUSIC, BROLL, TITLE, and RUNTIME\\
Programs & \multicolumn{2}{>{\raggedright\arraybackslash}p{12.9cm}}{same schema and stage instructions; three-stage on both, two-stage and multi-round on LongBench-Internal (text)}\\
\bottomrule
\end{tabular}

\medskip
\begin{tabular}[t]{@{}lrcrr@{}}
\toprule
\multicolumn{5}{@{}l}{\emph{(b) LongBench-Internal (video)}}\\
Band & Tasks & Vision tokens & Clips & Footage (s)\\
\midrule
short ($<$48k) & 47 & 4.7k / 11.9k / 47.3k & 1 (4) & 76.8\\
medium (48--96k) & 32 & 48.1k / 71.4k / 94.4k & 6 (10) & 96.6\\
long (96--250k) & 34 & 96.5k / 142.9k / 239.6k & 12.5 (20) & 322.2\\
beyond 250k (not run) & 4 & 263k--301k & 22.5 (25) & 344.4\\
\midrule
All & 117 & -- & 6 (25) & 116.0\\
\bottomrule
\end{tabular}
\hfill
\begin{tabular}[t]{@{}lrrr@{}}
\toprule
\multicolumn{4}{@{}l}{\emph{(c) LongBench-Internal (text)}}\\
Domain & Source & 32k & 128k\\
\midrule
single-document QA & 175 & 114--115 & 53--55\\
multi-document QA & 125 & 93--94 & 39--40\\
in-context learning & 81 & 74 & 45--48\\
code & 50 & 47--48 & 35\\
structured data & 33 & 32 & 29\\
dialogue & 39 & 27--31 & 0\\
\midrule
All & 503 & 388--393 & 201--207\\
\bottomrule
\end{tabular}
\end{table}

\FloatBarrier
\section{Kernels and Ports}\label{app:kernels}

\begin{table}[H]
\caption{\textbf{Kernel path per deployment.} Every system of a model, \vllm included, runs the same path. $^\dagger$The MLA prefill backend cannot be pinned in the configuration; each run records the one that ran.}
\label{tab:kernels}
\centering\scriptsize
\setlength{\tabcolsep}{4pt}
\begin{tabular}{@{}llp{1.6cm}p{1.9cm}p{2.5cm}p{4.4cm}l@{}}
\toprule
GPU & Model & Weights, TP & Prefill & Decode & Variable-length verification & MoE / other\\
\midrule
H200 & \glm & \raggedright BF16 (official), 1 & \raggedright FA3$^\dagger$ & \raggedright Triton MLA & \raggedright grouped (g32) variable-length builder on Triton MLA multi-token decode & Triton (TritonExperts, BF16)\\
H200 & \qdense & \raggedright BF16, 1 & \raggedright FA3 & \raggedright FA3 & \raggedright one FA3 variable-length call over the ragged batch & YaRN $\times$4.5\\
H200 & \qhybrid & \raggedright BF16, 1 & \raggedright FA3; FlashInfer GDN & \raggedright FA3; GDN decode & \raggedright FA3 variable-length; GDN speculative path & align-mode state\\
\bottomrule
\end{tabular}
\end{table}

Table~\ref{tab:kernels} lists each H200 deployment's path~\cite{tillet2019triton,shah2024flashattention3,ye2025flashinfer}; every system of a model carries it, so systems differ only in policy.
Verification always runs on a variable-length decode kernel, never a prefill kernel.
The KV cache is BF16 for \vllm, the +context reuse row of Figure~\ref{fig:ablation-draft}, and the BF16 rows of Table~\ref{tab:ablation}, and FP8 (E4M3) for \vllmfull and \sys with or without P/D, on the attention layers only for \qhybrid.
CUDA graphs run full and piecewise everywhere.
Where the decode backend keeps full graphs for uniform batches, as for the padded uniform g32 batches on Triton MLA, ragged verification steps run piecewise, and one-token speculative steps replay their own full graphs.
On H200 grouped-query and hybrid models use FlashAttention-3, because FlashInfer on sm\_90 sends every verifying request with more than one query token to a prefill kernel.
Pinned versions: CUDA 13.0, FlashInfer 0.6.16.post3, NIXL 1.3.1, transformers 5.17.0; vLLM base 0.26.0.

\para{Ports.}
Upstream vLLM pull requests are ported into the tree.
Two further changes extend existing paths: the g32 grouped variable-length verify builder on Triton MLA and full CUDA graphs for one-token speculative steps; every system carries both.

\para{Other KV precisions.}
In a decode attention kernel shared by all KV precisions at \qdense's geometry on the \devgpu, at 128k context and batch 4 to 8, an FP8 KV cache takes 0.52--0.53$\times$ the time of a BF16 KV cache, tracking the bytes it reads, while the 4-bit and 3-bit formats of TurboQuant~\cite{zandieh2026turboquant} read 3.8$\times$ and 5.0$\times$ fewer bytes yet take 3.2--3.7$\times$ longer, bound by their per-coordinate codebook lookups at 3--7\% of peak bandwidth.

\FloatBarrier
\section{Parameters and Constants}\label{app:rules}

\begin{table}[H]
\caption{\textbf{How every parameter is set.} Deployment-dependent quantities are derived by rule or measured on the deployment, and the remaining constants are the same for every model. The draft cap is fixed per architecture family.}
\label{tab:rules}
\centering\footnotesize
\begin{tabular}{@{}p{3.3cm}p{9.4cm}p{3.6cm}@{}}
\toprule
Quantity & How it is set & When\\
\midrule
\multicolumn{3}{@{}l}{\emph{Derived by rule from the deployment}}\\
Concurrency limit & $\lfloor$KV-pool blocks $\div$ one program's peak blocks$\rfloor$, peak at the last stage; recurrent-state blocks ($1+k+3$ per group) and held boundary blocks counted & once per deployment, from the measured pool\\
Programs per engine $N$ & $\lceil1.5\times$ the concurrency limit$\rceil$ estimated from the measured FP8 KV pool, so every system queues & frozen before the runs\\
Prefill chunk & 16,384 tokens & once per deployment\\
Stage output length $O$ & from natural-EOS runs on LongBench-Internal (text): 768 (\glm, \qdense), 1,024 (\qhybrid) & once per model, before the runs (200 programs at 32k on H200)\\
Admission headroom & block counts: running sequences, one decode step with draft tokens, own remaining prompt & every step\\
Kernels & the same ports and fixes for every system (Table~\ref{tab:kernels}) & per platform\\
\midrule
\multicolumn{3}{@{}l}{\emph{Measured once}}\\
Step-time table $L_B$, $A_B$, $s_B$, $\Tedges$ & deployment probe (Appendix~\ref{app:vb}); ragged steps seed $\rho$ & once per deployment; refused on mismatch\\
P/D time fits $\kappa$, $\Tkv$ & $\kappa$: least-squares fit on the step trace of one \sys run; $\Tkv$: fit on the connector's bring-up transfers (Appendix~\ref{app:pd}) & once per deployment and context\\
\midrule
\multicolumn{3}{@{}l}{\emph{Learned online}}\\
$\rho$ (adaptive draft length) & measured-to-predicted ratio per step class; moving average of weight 0.1, used after 10 steps, probe prior & every step\\
Guard factor $\gamma$ & $\times1.1$ per step while the last 32 pure verifying steps lose more than 5\% of their decode seconds, up to 64; every 16th drafted step decides at $\gamma=1$ & every verifying step\\
Acceptance $a_i(j)$ & counts per score bin $\times$ position, shrunk toward the previous position, non-increasing in $j$ & every verification\\
$\rho_{\mathrm{dec}}$, $\rho_{\mathrm{mix}}$, $\rho_{\mathrm{pre}}$ (P/D) & measured-to-predicted ratio per step class, after 10 steps & every step; pushed about once a second\\
Arrival probability estimate $\psucc\cdot\hat S(\text{age})$ & observed hits, expiries and finish-to-arrival gaps & every step\\
\midrule
\multicolumn{3}{@{}l}{\emph{Fixed constants, the same for every model}}\\
Draft cap $k$, tree depth & 16 and 32 for attention models; 8 and 24 for the hybrid, by the family's state-memory budget & configuration\\
Adaptive draft length & free share $\epsilon=3\%$; tile threshold 10\%; score-bin edges $\{1,2,4,8,16\}$; shrinkage $w=4$; exploration on the first 64 drafted steps, then every 16th & configuration\\
Hold & release threshold 0.05; prior gap 5\,s & configuration\\
$\delta$ budget & $\delta=1$, fixed before the runs (sweep 0.1, 0.25, 0.5, 1, $\infty$ run as 1000, plus 2 and 4 on \glm, in runs separate from Table~\ref{tab:main}); $W=10$\,s; $\eta=0.5$, so $\cstep=5$\,s at $\delta=1$; $\epsseg=0.25$ & configuration\\
Dispatcher and transport & tail at two programs per engine; at most 16,384 read descriptors per step; lease 600\,s; read margin 5\,s; hold until the successor's first token & configuration\\
\bottomrule
\end{tabular}
\end{table}

Table~\ref{tab:rules} lists every quantity \sys sets; none is tuned per model.
Three kinds are not fixed: those derived by a rule from the measured deployment, those measured once per deployment and bound to its engine configuration, and those learned online from the run's own steps.
The rest are constants chosen once for all models, set during development on the \devgpu before the formal runs and frozen with the code version.
The draft cap and its tree depth alone depend on the architecture family, through the recurrent-state slots that a draft token needs on hybrid models.
$\delta$ is a knob whose sweep traces the curve of Figure~\ref{fig:pd}; the main configuration fixes $\delta=1$ and 2P2D on every model.

\FloatBarrier
\section{Supplementary Results}\label{app:supp}

The floats below hold values the main text summarizes, all from the formal runs: Table~\ref{tab:e2e} the mean program end-to-end latency of every cell, Table~\ref{tab:video-full} every counter of the video runs, Table~\ref{tab:mech} the mechanism counters of \S\ref{sec:eval-overhead}, and Table~\ref{tab:sources} the runs behind three numbers of the main text.
End-to-end latency runs from a program's submission to the end of its refinement stage and includes the dispatcher's hold under P/D, and its P/D columns run \vllmfull at its cheapest split and \sys at 2P2D with $\delta=1$.
In the video table, cost reduction is over \vllm, or over \vllmfull under P/D, reuse is the share of later stages' matched prefix read from the cache with the rest recomputed, and acceptance counts the accepted draft tokens per verification step in the feedback\,/\,refinement stage, derived from accepted and output tokens.
\vllm on \kimi holds two sequences with a BF16 KV cache.

\para{Mechanism counters.}
Holds count the holds with a later stage that its successor consumed and those yielded under pressure.
The hold a program's last stage leaves expires unused (29/13/16 holds).
Reused prefix divides reused by matched prefix tokens of later stages, and recomputed counts matched minus reused tokens, block-granular on \qhybrid.
Preemptions count all causes, and the wait added by admission is the time a stage waits in \sys before it reaches the engine.
Held blocks are the blocks pinned by holds over the KV pool, weighted by step time.
Kept divides kept by proposed draft tokens, and drafted steps split the steps with drafts into those in which adaptive draft length verified the drafts and those in which it dropped them as not worth their verification time.
A later stage's home is the instance that already holds the predecessor's KV, at the main-table P/D point.

\begin{table}[H]
\caption{\textbf{Mean program end-to-end latency} (s) for the cells of Tables~\ref{tab:nopd}, \ref{tab:main} and~\ref{tab:video}. $^\ddagger$Colocated systems on one H200 with 24 tasks, P/D systems on four H200 with 48.}
\label{tab:e2e}
\centering\scriptsize
\setlength{\tabcolsep}{4pt}
\newcommand{\hd}[1]{\begin{tabular}[b]{@{}c@{}}#1\end{tabular}}
\begin{tabular}{@{}llrrrrr@{}}
\toprule
Model & Context & \vllm & \hd{\vllmfull\\w/o P/D} & \hd{\ours\\\textbf{w/o P/D}} & \vllmfull & \ours \\
\midrule
\glm & 128k & 1{,}756 & 1{,}830 & \best{841} & 2{,}233 & \scnd{859} \\
 & 32k & 1{,}024 & 1{,}123 & \best{646} & 1{,}718 & \scnd{658} \\
\qdense & 128k & 929 & 725 & \scnd{295} & 857 & \best{245} \\
 & 32k & 580 & 355 & \scnd{172} & 440 & \best{159} \\
\qhybrid & 128k & 1{,}014 & 1{,}020 & \scnd{423} & 1{,}129 & \best{375} \\
 & 32k & 476 & 349 & \scnd{214} & 428 & \best{211} \\
\kimi & 128k & 418 & \scnd{288} & \best{122} & -- & -- \\
 & 32k & 151 & \scnd{120} & \best{72} & -- & -- \\
\midrule
\qhybrid & video$^\ddagger$ & 1{,}096 & 1{,}030 & \scnd{407} & 688 & \best{223} \\
\kimi & video & 390 & \scnd{364} & \best{237} & -- & -- \\
\bottomrule
\end{tabular}
\end{table}

\begin{table}[H]
\caption{\textbf{Video editing, full counters} (the runs of Table~\ref{tab:video}). Cost in \$/1M tokens; Acc.: accepted draft tokens per verification step.}
\label{tab:video-full}
\centering\scriptsize
\setlength{\tabcolsep}{4pt}
\begin{tabular}{@{}lrrrr@{}}
\toprule
System & Cost\,\lo & Cost red.\,\hi & Reuse\,\hi & Acc.\,\hi \\
\midrule
\multicolumn{5}{@{}l}{\emph{\qhybrid, H200}}\\
\vllm & 0.480 & 1$\times$ & 0.00 & -- \\
\vllmfullnopd & \scnd{0.438} & \scnd{1.10$\times$} & 0.00 & 1.25\,/\,3.25 \\
\oursnopd & \best{0.201} & \best{2.39$\times$} & \best{0.99} & \best{1.43\,/\,4.05} \\
\midrule
\multicolumn{5}{@{}l}{\emph{\qhybrid, H200, P/D (2P2D, 48 tasks); Cost red.\ over \vllmfull}}\\
\vllmfull & 0.775 & 1$\times$ & 0.28 & \best{1.37\,/\,4.76} \\
\ours & \best{0.348} & \best{2.23$\times$} & \best{0.98} & 1.22\,/\,3.54 \\
\midrule
\multicolumn{5}{@{}l}{\emph{\kimi, B200}}\\
\vllm & 3.910 & 1$\times$ & 0.00 & -- \\
\vllmfullnopd & \scnd{3.461} & \scnd{1.13$\times$} & 0.00 & 0.72\,/\,1.91 \\
\oursnopd & \best{2.605} & \best{1.50$\times$} & \best{0.88} & \best{1.51\,/\,4.48} \\
\bottomrule
\end{tabular}
\end{table}

\begin{table}[H]
\caption{\textbf{Mechanism counters} (H200, three-stage, 128k context), for \sysnopd unless marked.}
\label{tab:mech}
\centering\scriptsize
\setlength{\tabcolsep}{4pt}
\begin{tabular}{@{}lccc@{}}
\toprule
Counter & \glm & \qdense & \qhybrid\\
\midrule
Holds consumed / yielded (\%) & 100/0 & 100/0 & 100/0\\
Reused prefix (\%) / recomputed (tokens) & 100/0 & 100/0 & 100/0\\
Preemptions & 1 & 0 & 0\\
Wait added by admission (s) & $<$0.001 & $<$0.001 & $<$0.001\\
Held blocks, share of pool-time (\%) & 0.45 & 0.88 & 0.77\\
Draft tokens kept (\%) & 2.0 & 93.4 & 99.5\\
Drafted steps verified / dropped (\%) & 5.8/86.1 & 97.3/0.8 & 96.0/3.0\\
Calibration error ECE (\%) & 4.5 & 1.0 & 1.3\\
\sys: later stages on their home (\%) & 96.7 & 90.2 & 85.3\\
\bottomrule
\end{tabular}
\end{table}

\begin{table}[H]
\caption{\textbf{Runs behind numbers of \S\ref{sec:eval-e2e} and \S\ref{sec:eval-breakdown}} (H200, three-stage). Reuse is the share of later stages' matched-prefix tokens read from cache.}
\label{tab:sources}
\centering\scriptsize
\setlength{\tabcolsep}{4pt}
\begin{tabular}{@{}llr@{}}
\toprule
Number & Runs & Value\\
\midrule
6--39\% & Reuse of \vllmfullnopd, \glm\,/\,\qdense\,/\,\qhybrid, 128k & 11.7\,/\,16.8\,/\,5.9\%\\
 & same, 32k & 12.8\,/\,28.7\,/\,38.7\%\\
25\% & \glm, 128k, FP8 KV, no drafting\,/\,native\,/\,adaptive & 1{,}074.8\,/\,1{,}341.6\,/\,1{,}089.2\,s\\
1.29, 1.15, 1.06$\times$ & \qdense, 32k, context reuse, no drafting, BF16\,/\,FP8 KV & 410.4\,/\,317.7\,s\\
 & \qhybrid, same & 303.5\,/\,264.9\,s\\
 & \glm, same & 891.0\,/\,839.5\,s\\
\bottomrule
\end{tabular}
\end{table}

\end{document}